%% file: main.tex
\documentclass[a4paper,11pt]{article}
\usepackage{pbench-arxiv}
\input{metadata}

\input{macros}

\begin{document}
\makepbenchtitle
\input{sections/abstract}
\clearpage
\ifPBcontents
  \tableofcontents
  \clearpage
\fi
\input{sections/introduction}
\input{sections/teaser}
\input{sections/related_work}
\input{sections/platform}
\input{sections/evaluation}
\input{sections/results}
\input{sections/discussion}
\phantomsection
\addcontentsline{toc}{section}{References}
\bibliographystyle{unsrtnat}
\bibliography{references}
\clearpage
\appendix
\input{sections/appendix}
\end{document}

%% file: metadata.tex
\newcommand{\PBshorttitle}{PrototypeBench}
\newcommand{\PBsubtitle}{Real-World Robot Evaluation with Reproducible Scenes,
  Automated Scene Switching, and Process Understanding}
\newcommand{\PBauthors}{%
  Guoyang Xia\textsuperscript{1,*}\quad
  Kun Peng\textsuperscript{1,*}\quad
  Zeyu Liao\textsuperscript{1,*}\quad
  Chenbo L\"u\textsuperscript{1,*}\quad
  Haofu Yu\textsuperscript{1}\\[3pt]
  Shuwen Zhang\textsuperscript{1}\quad
  Yueyan Li\textsuperscript{1}\quad
  Haibo Wang\textsuperscript{1}\quad
  Dapeng Li\textsuperscript{1}\quad
  Zundi Ke\textsuperscript{1}\\[3pt]
  Mengke Cui\textsuperscript{1}\quad
  Guanlin Li\textsuperscript{1}\quad
  Hongjin Ji\textsuperscript{2,3}\quad
  Luoyang Sun\textsuperscript{4,5,3}\quad
  Fengfa Li\textsuperscript{3}\\[3pt]
  Lei Ren\textsuperscript{3}\quad
  Xiaojie Wang\textsuperscript{1}\quad
  Caixia Yuan\textsuperscript{1}\quad
  Fangxiang Feng\textsuperscript{1,\textdagger}}
\newcommand{\PBaffiliations}{%
  \textsuperscript{1}Beijing University of Posts and Telecommunications\\
  \textsuperscript{2}The Chinese University of Hong Kong, Shenzhen\quad
  \textsuperscript{3}Li Auto Inc.\\
  \textsuperscript{4}Institute of Automation, Chinese Academy of Sciences\quad
  \textsuperscript{5}University of Chinese Academy of Sciences}
\newcommand{\PBauthornotes}{%
  \textsuperscript{*}Equal contribution.\qquad
  \textsuperscript{\textdagger}Corresponding author.}
\newcommand{\PBlinks}{}
\newif\ifPBcontents
\PBcontentstrue 
\hypersetup{pdftitle={PrototypeBench: Real-World Robot Evaluation with
  Reproducible Scenes, Automated Scene Switching, and Process Understanding},
  pdfauthor={Guoyang Xia; Kun Peng; Zeyu Liao; Chenbo Lü; Haofu Yu;
    Shuwen Zhang; Yueyan Li; Haibo Wang; Dapeng Li; Zundi Ke; Mengke Cui;
    Guanlin Li; Hongjin Ji; Luoyang Sun; Fengfa Li; Lei Ren; Xiaojie Wang;
    Caixia Yuan; Fangxiang Feng},pdfsubject={Robot manipulation evaluation}}

%% file: macros.tex
\newcommand{\qwenA}{Qwen3.5-27B}
\newcommand{\qwenB}{Qwen3.8-27B}
\newcommand{\proc}{ProcVLM-2B}

%% file: sections/abstract.tex
\begin{abstract}
Reliable real-world benchmarking of vision-language-action (VLA) policies
requires not only standardized task scenes, but also reproducible physical
transitions and validated process assessment. We present
\PBhighlight{PrototypeBench} (PBench), a manipulation benchmarking platform
integrating modular 3D-printed task fixtures, an automated tray-based
scene-switching mechanism verified at 100\% reliability over 180 consecutive
exchanges, and rule-grounded process assessment of execution videos.
\PBhighlight{PBench-VLA} spans nine tasks across four scene families, scoring
weighted partial credit, procedural rule compliance, and multi-stage
prerequisites. Evaluating five VLA policies over 135 real-world trials reveals
pronounced task-dependent variation, with normalized credit ranging from
19.91\% to 64.44\%, alongside recurring violations of non-target constraints
and subtask boundaries. Across 675 multi-seed trials in corresponding MuJoCo
scenes, simulation scores correlate positively with physical performance at
$r = 0.81$ and preserve coarse capability tiers, yet exhibit fine-grained rank
inversions, underscoring the necessity of physical testing.
\PBhighlight{PBench-VLM} evaluates whether vision-language models (VLMs) can
reliably judge robot execution across supplied clips, endpoint prerequisites,
and unsegmented videos. On fixed-evidence benchmarks, one-shot Qwen3.8-27B
achieves 72.68\% joint action-attribute accuracy and 77.34\% prerequisite
accuracy, whereas full-video retrieval across 215 episodes yields only 25.09\%
localization recall and 17.31\% joint recall at temporal IoU 0.5, with zero
dangerous-event recovery. Together, these findings underscore current gaps in
policy compliance and automated video judging, and offer a practical,
reproducible testbed for advancing real-world robot evaluation.

\vspace{4pt}
{\color{PBRule}\hrule height 0.5pt}
\vspace{5pt}
\noindent\begin{tabularx}{\linewidth}{@{}lY@{}}
\PBhighlight{Project Page:} & \url{https://pbench-team.github.io/PrototypeBench/} \\[2pt]
\PBhighlight{Code:} & \url{https://github.com/PBench-Team/PBench-VLA-Sim} \\
 & \url{https://github.com/PBench-Team/PBench-VLM} \\[2pt]
\PBhighlight{Hardware:} & \url{https://github.com/PBench-Team/PBench-Hardware} \\[2pt]
\PBhighlight{Datasets:} & \url{https://huggingface.co/datasets/PBench/PBench-Real} \\
 & \url{https://huggingface.co/datasets/PBench/PBench-Sim} \\
 & \url{https://huggingface.co/datasets/PBench/PBench-VLM}
\end{tabularx}
\end{abstract}

%% file: sections/introduction.tex
\section{Introduction}
The development of vision-language-action (VLA) models has opened new
possibilities for generalist robot policies that understand natural-language
instructions and execute diverse manipulation tasks~\cite{pi0,pi05}.
As policy capabilities and task coverage expand, measuring real execution
capability in a reproducible, comparable, and scalable manner has become an
important problem in robot manipulation research. Simulation benchmarks such
as LIBERO, CALVIN, and SimplerEnv provide controlled environments for
large-scale experimentation~\cite{libero,calvin,simpler}. However, object
contact, friction, deformation, and errors in perception and control are
difficult to capture fully in simulation. Performance in simulation therefore
cannot replace validation on physical hardware. Standardized real-world
benchmarks provide an essential basis for understanding the scope of a
policy's capabilities and its reliability in practical deployment.

Compared with simulation, the difficulty of real-world evaluation lies not
only in executing tasks but also in consistently providing the same test
conditions. First, the reproducibility of a test scene is constrained by
object availability and construction procedures. Scenes built from specific
commercial products can be affected by regional supply, product revisions,
and assembly differences, making it difficult for different laboratories to
reproduce consistent object geometry, interaction structures, and initial
configurations. Second, evaluation across multiple scenes still involves
scene replacement, object resetting, and state inspection. Manual
intervention limits experimental throughput and introduces additional
operational variation. In particular, resetting objects within a scene and
switching between different scenes are distinct problems: the former
restores a task's initial state, whereas the latter changes the environment
and task combination to be evaluated. Scalable multi-task evaluation thus
requires an explicit mechanism for switching between scenes, in addition to
the design of the scenes themselves.

Beyond physical test conditions, automated interpretation of the execution
process also affects the scalability of real-world evaluation. A final
success label does not fully describe subtask progression, dangerous
behavior, or sustained stagnation during long-horizon manipulation.
Manually reviewing execution videos segment by segment adds further
evaluation cost. Vision-language models (VLMs) offer a possible means of
automatically analyzing robot execution videos, but whether general video
understanding translates into reliable judgments that respect task
semantics and scoring rules requires dedicated validation. Real-world
evaluation must therefore assess not only whether a policy can complete a
task, but also whether an automated judge can accurately identify key events
within the execution process.

To address these problems, we present PrototypeBench (PBench), a benchmark
and supporting system for standardized real-world manipulation evaluation.
The term ``Prototype'' reflects two design principles. First, real
manipulation scenes are abstracted into physical prototypes that preserve
their key interaction structures and can be reproduced through 3D printing.
Second, these scenes form the basis of a prototype evaluation facility that
integrates scene switching, policy execution, and process assessment.
PBench comprises two interconnected components: PBench-VLA evaluates the
physical execution capabilities of robot policies, while PBench-VLM
evaluates models' ability to interpret the execution process. The two
components share physical tasks and the resulting execution data, jointly
supporting the study of reproducible and scalable real-world evaluation.
Figure~\ref{fig:overview} provides an overview of the platform and workflow.

PBench-VLA primarily uses an SO-101 robot arm and abstracts representative
tasks from household and kitchen manipulation. Its test scenes are built
from modular 3D-printed objects. Scene design balances task diversity with
the manipulation capabilities of the platform: object structures and
operational constraints are moderately simplified while preserving key
interaction structures and task semantics. The resulting tasks assess
basic manipulation, language-instruction following, and the stability of
long-horizon execution. Standardized object modeling files, assembly
procedures, and object-placement protocols on scene trays aim to reduce
dependence on particular commercial products and provide explicit physical
configuration specifications for cross-laboratory reproduction. We further
design a scene-switching device driven by stepper motors and lead-screw
linear guides. Automated storage, retrieval, and transfer of scene trays
support the replacement of test scenes, providing hardware support for
reducing manual scene changes during multi-scene evaluation.

PBench-VLM uses real robot execution videos from PBench-VLA to construct
process-evaluation data and tasks grounded in task semantics. Human
annotations cover temporal intervals associated with scoring events,
dangerous behavior, task stagnation, and the prerequisites for progressing
between subtasks. Evaluation distinguishes two levels: determining event
categories and whether scoring conditions are satisfied in a supplied video
segment, and locating task-relevant event intervals in a complete execution
video. For tasks with sequential dependencies, a judge must additionally
determine whether the current execution state satisfies the conditions for
entering the next subtask. This design separates the assessment of policy
execution from the validation of judge reliability, providing a basis for
studying the capabilities and limitations of VLMs and video agents in
robot-process evaluation.

Our main contributions are as follows:
\begin{enumerate}
\item We introduce PBench-VLA for low-cost real-world manipulation evaluation.
Modular 3D-printed scenes and explicit physical configuration protocols
support task reproduction, with evaluation organized around basic
manipulation, language-instruction following, and long-horizon execution.
\item We design a mechanical scene-switching device that supports automated
tray storage, retrieval, and transfer. It incorporates cross-scene changes
into the evaluation system and provides a reusable hardware implementation
for continuous testing across multiple scenes.
\item We construct PBench-VLM, a process-evaluation benchmark linked to real
policy execution data. It covers event-clip interpretation, temporal
localization in full videos, and subtask-prerequisite assessment to evaluate
the applicability of automated judges to robot evaluation.
\end{enumerate}

We plan to release the scene-object modeling files and mechanical design
drawings of the switching device to support reproduction and further
extension of the evaluation facility. By combining reproducible physical
tasks with the study of automated assessment, PBench provides an experimental
foundation for comparable and scalable real-world manipulation evaluation.

%% file: sections/teaser.tex
\begin{figure}[H]
\centering
\includegraphics[width=\linewidth]{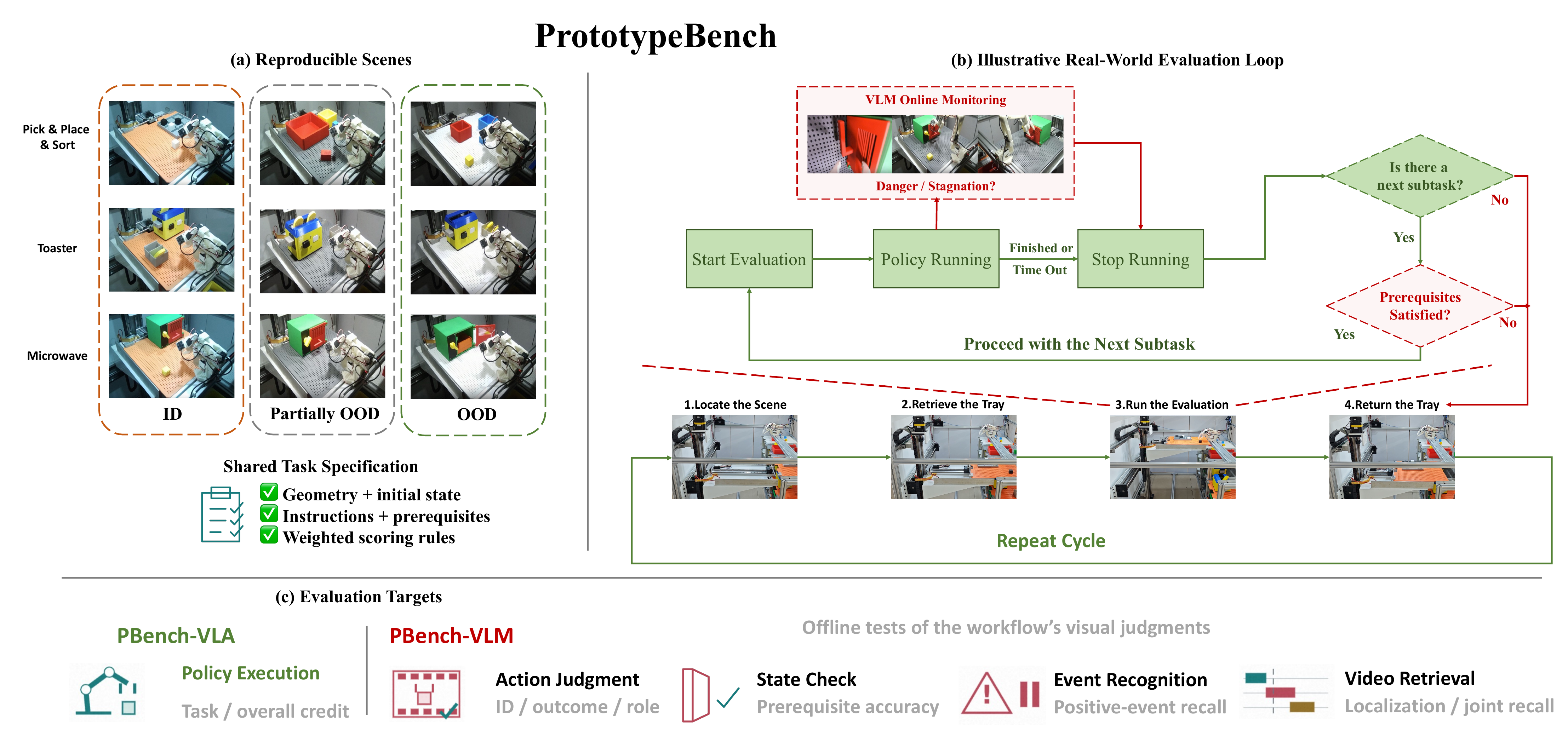}
\caption{Overview of PrototypeBench. (a) Reproducible task scenes are
organized into shared tray-based configurations with specified geometry,
initial states, instructions, prerequisites, and weighted scoring rules.
(b) The illustrative real-world evaluation loop shows scene localization,
tray retrieval, policy execution, evaluation, and tray return, with visual
checks for possible danger or stagnation and prerequisite satisfaction before
the next subtask. (c) The benchmark separates PBench-VLA policy-execution
credit from PBench-VLM process-evaluation targets, including action judgment,
state checking, event recognition, and video retrieval. The VLM experiments
reported in this paper are offline.}
\label{fig:overview}
\end{figure}

%% file: sections/related_work.tex
\section{Related Work}
\begin{table}[H]
\centering
\caption{Real-world benchmark capabilities.
$\checkmark$: reported; --: not reported.}
\label{tab:benchmark-comparison}
\small
\setlength{\tabcolsep}{4pt}
\renewcommand{\arraystretch}{1.12}
\begin{tabularx}{\textwidth}{@{}Y*{6}{>{\centering\arraybackslash}p{1.90cm}}@{}}
\toprule
Benchmark & Automatic scene reset & Fabrication files &
Language-conditioned tasks & Partial-credit / progress scoring &
Automatic physical scene switching & Independent evaluator validation \\
\midrule
RAMP~\cite{ramp}
& -- & $\checkmark$ & -- & $\checkmark$ & -- & -- \\
FurnitureBench~\cite{furniturebench}
& -- & $\checkmark$ & -- & $\checkmark$ & -- & -- \\
FMB~\cite{fmb}
& -- & $\checkmark$ & -- & -- & -- & -- \\
AutoEval~\cite{autoeval}
& $\checkmark$ & -- & $\checkmark$ & -- & -- & $\checkmark$ \\
RoboChallenge~\cite{robochallenge}
& -- & -- & $\checkmark$ & $\checkmark$ & -- & -- \\
GM-100~\cite{gm100}
& -- & -- & $\checkmark$ & $\checkmark$ & -- & -- \\
RoboDojo~\cite{robodojo}
& -- & -- & $\checkmark$ & $\checkmark$ & -- & -- \\
VLA-REPLICA~\cite{replica}
& -- & -- & $\checkmark$ & -- & -- & -- \\
\midrule
\textbf{PrototypeBench}
& -- & $\checkmark$ & $\checkmark$ & $\checkmark$ & $\checkmark$ & $\checkmark$ \\
\bottomrule
\end{tabularx}%

\end{table}

\subsection{Manipulation Benchmarks and Reproducibility}
Simulation benchmarks such as LIBERO and Simpler enable controlled,
repeatable policy evaluation~\cite{libero,simpler}. Real-world benchmarks
extend evaluation to physical interaction: GM-100 studies diverse human--object
tasks~\cite{gm100}, RoboDojo combines simulation and real-world
testing~\cite{robodojo}, and VLA-REPLICA explores low-cost reproducible evaluation
with an SO-101 setup~\cite{replica}. AutoEval~\cite{autoeval} focuses on
automatic reset to
reduce manual intervention during repeated real-world evaluation. In contrast,
PBench addresses multi-scene operation through printable fixtures, a shared
tray-based workspace, and automated scene switching.
RAMP, FurnitureBench, and FMB provide manufacturable task objects for
assembly and functional manipulation~\cite{ramp,furniturebench,fmb}.
Table~\ref{tab:benchmark-comparison} contrasts representative real-world
benchmarks. PBench combines diverse mechanism interactions and task constraints
with physical scene switching and independent visual process evaluation.

\subsection{Process Understanding and Video-Based Evaluation}
RoboReward and ProcVLM explore vision-language rewards and procedure-aware
progress evaluation for robotics~\cite{roboreward,procvlm}. VideoAgent and
WorldMM use temporal memory and retrieval for video
understanding~\cite{videoagent,worldmm}. Building on these directions, PBench distinguishes
action identity, physical outcome, evidence role, task prerequisites, and
dangerous or stagnation events. It evaluates both interpretation of supplied
clips and retrieval of annotated evidence from complete execution videos.

%% file: sections/platform.tex
\section{PBench-VLA: Platform and Task Design}
\label{sec:platform}

\subsection{Reproducible Scenes and Generalization Conditions}
The platform abstracts household and kitchen interactions into printable scene
fixtures arranged on a common tray. The specification defines the geometry,
mounting locations, initial object states, and mechanism states. Geometry files
and locating holes support reconstruction, although friction, assembly
clearance, and manufacturing error may still differ across printers and
laboratories.

The platform contains four scene families: grid placement, block sorting,
toaster manipulation, and microwave manipulation. They respectively evaluate
spatial selection, attribute conjunction, ordered operations, and multi-stage
state transitions. The 3D-printed appliances preserve key mechanical
interaction structures as standardized task fixtures, focusing evaluation on
manipulation precision and rule compliance.

All policy-training demonstrations were collected on orange trays. The three
test conditions progressively introduce bundled generalization shifts: $x$-1
uses the seen layout and instructions; $x$-2 changes the tray background and
applies small layout offsets under seen instructions; and $x$-3 evaluates
scene--task combinations absent from the demonstrations (Table~\ref{tab:conditions}).
In the task numbering of Table~\ref{tab:tasks}, the prefix $1\text{-}x$ groups
tabletop object tasks---grid placement (1-1) and block sorting (1-2, 1-3)---across
the three conditions, whereas $2\text{-}x$ and $3\text{-}x$ correspond to the
toaster and microwave families, respectively.

\begin{table}[tbp]
\centering
\caption{Training-relative test conditions. ``Seen'' refers to the policy
demonstrations collected for this work.}
\label{tab:conditions}
\small
\begin{tabularx}{\columnwidth}{@{}lYY@{}}
\toprule
Condition & Physical configuration & Task relation \\
\midrule
$x$-1 / orange & Collection layout and tray background & Seen task and instruction \\
$x$-2 / gray & Changed background and small layout offsets & Seen instruction \\
$x$-3 / white & Configuration absent from demonstrations & Unseen scene--task combination \\
\bottomrule
\end{tabularx}
\end{table}


\begin{table}[tbp]
\centering
\caption{Task definitions and scoring points. Numbers in parentheses are
weights; each numbered task has a maximum score of 1 per round. Stages are
sequential language-instructed subtasks. Tasks 3-1 and 3-2 share the scoring
sequence but use different test configurations (Table~\ref{tab:conditions}).
Targets may vary across predefined rounds.}
\label{tab:tasks}
\small
\begin{tabularx}{\textwidth}{@{}>{\raggedright\arraybackslash}p{1.1cm}cY>{\raggedright\arraybackslash}p{2.8cm}@{}}
\toprule
Task & Stage & Operations and scoring points & Main requirement \\
\midrule
\multicolumn{4}{@{}l}{\textbf{Grid placement}} \\
\addlinespace[2pt]
1-1 & 1 & Grasp the instructed color piece (0.50); place it in the designated cell (0.50). & Color and spatial selection \\
\midrule
\multicolumn{4}{@{}l}{\textbf{Block sorting}} \\
\addlinespace[2pt]
1-2 & 1 & Red rectangular and L-shaped blocks into the medium red box; blue and green rectangular blocks into the small yellow box. Grasp and placement are scored separately for each object (0.125 each). & Attribute conjunction \\
\midrule
1-3 & 1 & Red cube into the small red box; yellow cube into the small blue box. Grasp and placement are scored separately (0.15 each); leave the blue cube untouched and return the arm to its designated home configuration (0.40). & Selective action and inhibition \\
\midrule
\multicolumn{4}{@{}l}{\textbf{Toaster}} \\
\addlinespace[2pt]
2-1 & 1 & Take bread from the front box; place it stably in the right slot; lower the gray lever; press the black button (0.125 each). & Source and operation order \\
\cmidrule(lr){2-3}
 & 2 & Press the white button; raise the gray lever; take bread from the left slot; place it stably in the rear box (0.125 each). & \\
\midrule
2-2 & 1 & Take bread from the left slot and place it stably in the rear box; take bread from the right slot and place it stably in the front box (four actions, 0.125 each). & Multiple-object state transfer \\
\cmidrule(lr){2-3}
 & 2 & Take bread from the front box; place it stably in the right slot; lower the gray lever; press the black button (0.125 each). & \\
\midrule
2-3 & 1 & Take bread from the rear box; place it stably in the left slot; lower the gray lever; press the black button (0.25 each). & Unseen scene--task combination \\
\midrule
\multicolumn{4}{@{}l}{\textbf{Microwave}} \\
\addlinespace[2pt]
3-1, 3-2 & 1 & Open the door; pull out the drawer (0.10 each). & Multi-stage manipulation and state continuity \\
\cmidrule(lr){2-3}
 & 2 & Grasp the 3D-printed tiramisu block; place it in the drawer; close the drawer; close the door; turn the knob clockwise (0.10 each). & \\
\cmidrule(lr){2-3}
 & 3 & Turn the knob counterclockwise; open the door; pull out the drawer (0.10 each). & \\
\midrule
3-3 & 1 & Pull out the drawer (0.20). & Initial-state and task recombination \\
\cmidrule(lr){2-3}
 & 2 & Grasp the tiramisu; place it in the drawer (0.10 each); close the drawer; close the door; turn the knob clockwise (0.20 each). & \\
\bottomrule
\end{tabularx}

\end{table}

The nine tests in Table~\ref{tab:tasks} are each executed in three rounds,
giving 27 numbered-task trials per complete policy evaluation. Each round
fixes a concrete initial layout and target instruction (for example, specific
colors and target cells in the grid task). Multi-stage trials are recorded per
subtask, yielding individual execution episodes for video analysis.

\subsection{Scene Switching and Controlled Execution}

\begin{figure}[tbp]
\centering
\includegraphics[width=\linewidth]{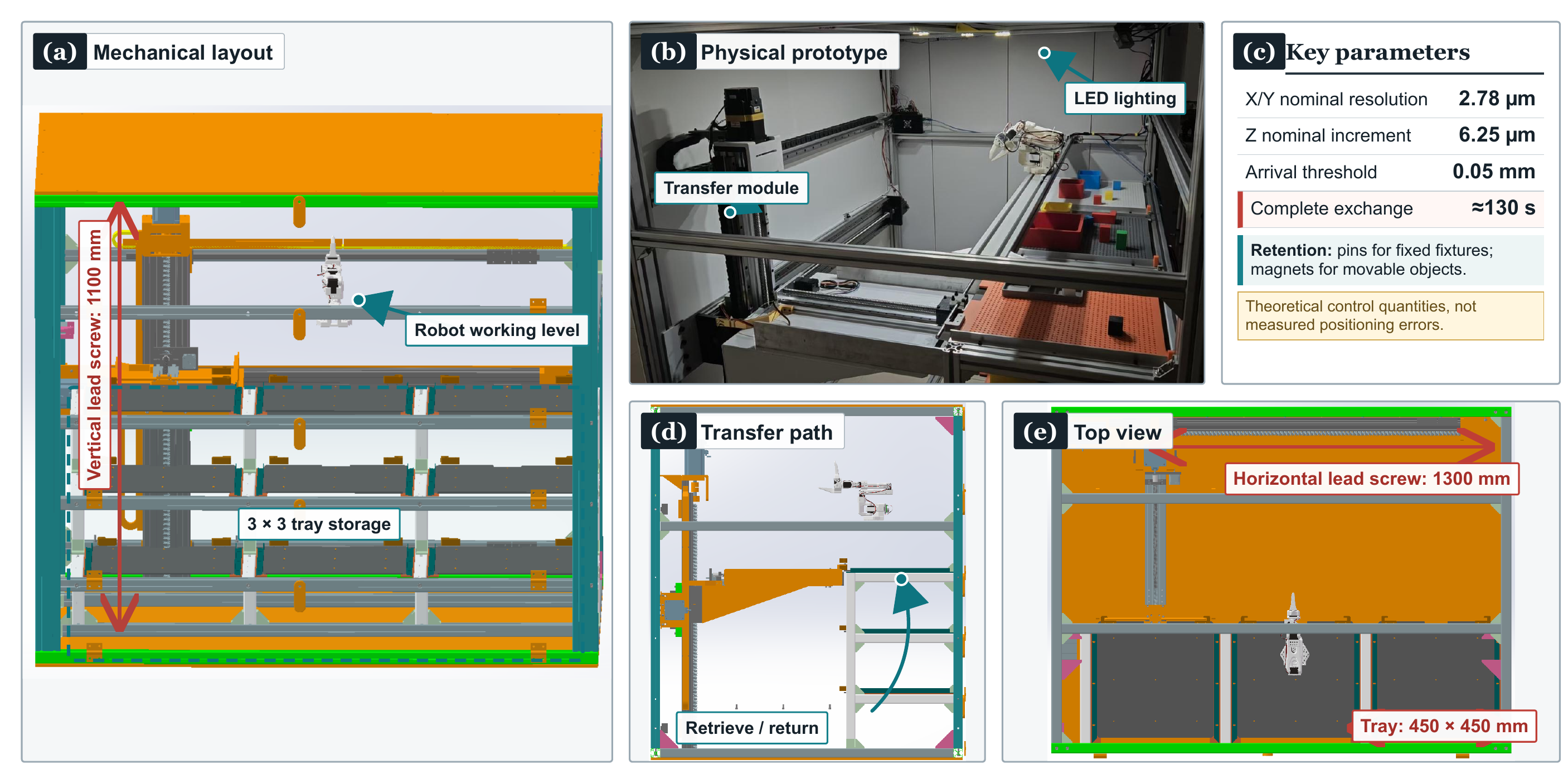}
\caption{Scene-switching mechanism. (a) Mechanical layout, (b) physical
prototype, (c) key parameters, (d) tray-transfer path, and (e) top-view
dimensions. Motion resolutions are theoretical values derived from the drive
configuration.}
\label{fig:scene-switching}
\end{figure}

A three-axis, stepper-driven linear mechanism exchanges
$450\times450\,\mathrm{mm}$ scene trays between a $3\times3$ storage rack and
a common robot workspace (Fig.~\ref{fig:scene-switching}). The vertical and
horizontal lead screws are 1100 and 1300 mm long, respectively, and all three
lead screws have a lead of $10\,\mathrm{mm/rev}$. The minimum commanded angle
of the X and Y axes is $0.1^\circ$, corresponding to a theoretical linear
resolution of approximately $2.78\,\mu\mathrm{m}$; the Z axis uses 1600 steps
per revolution, corresponding to $6.25\,\mu\mathrm{m}$. The software arrival
threshold is $0.05\,\mathrm{mm}$.

Fixed fixtures such as the toaster and microwave are secured to the tray with
locating pins, while movable objects are retained at predefined initial
positions by magnetic attachments. The enclosure includes LED lighting for a
controllable illumination configuration. Returning the current tray to its
assigned storage position and delivering the next tray to the workspace takes
approximately $130\,\mathrm{s}$.

After the tray positions were initialized and aligned, the mechanism was used
for 20 complete evaluation rounds, totaling 180 complete tray-exchange cycles.
Each cycle comprised returning the current tray and retrieving the next tray.
An exchange was considered successful when both operations completed without
a transport interruption or manual intervention. All 180 exchanges completed
successfully, giving an observed success rate of 100\% in this run. The tray
guides and transfer interfaces reserve mechanical clearance, and storage and
workspace target positions can be adjusted during setup to accommodate
assembly variation.

Empty and loaded motion phases use the corresponding path constraints. The
tray remains in the workspace while the policy runs. Before return, the policy
is stopped and the robot is brought to its safe recovery configuration.
Uncertain transport state or a motion anomaly pauses the workflow for
confirmation. This mechanism automates tray exchange; initializing movable
objects and restoring door, drawer, button, and lever states still requires
the checks specified for each trial.

A common workbench interface connects policy backends while retaining their
model-specific observation preprocessing and action representations.
Commands undergo format, finite-value, and motion-constraint checks before
execution. Multi-view video, robot state, and execution-stage information are
recorded. Policy execution and system recovery are marked separately so that
recovery motions are not credited to the policy, providing clean execution
recordings for subsequent offline process annotation and evaluation.

\subsection{Scoring and Subtask Prerequisites}
\label{sec:scoring}
A test instance specifies the layout, initial state, sequential instructions,
scoring rules, and inter-subtask prerequisites. Multi-stage tasks preserve the
environment produced by preceding stages. All methods use the same instance
requirements and scoring rules, while termination causes such as timeout or
manual interruption are retained in the execution record.

For trajectory $\xi$, weighted partial credit is
\begin{equation}
S(\xi)=\frac{\sum_{i=1}^{M}w_i r_i(\xi;\mathcal R)}{\sum_{i=1}^{M}w_i},
\qquad r_i\in[0,1],\quad w_i>0.
\label{eq:score}
\end{equation}
The rule-dependent fraction $r_i$ includes action admissibility, not only the
final object state. A physically completed but rule-violating action can
therefore receive partial or no credit. Table~\ref{tab:tasks} lists the task operations and scoring weights. Averaged
weighted partial credit captures incremental task progression alongside strict
binary success.


Task 1-3 requires leaving the blue non-target cube untouched throughout
execution and returning the arm to its designated home configuration,
independently of the other target-object outcomes. In toaster tasks, actions
after the first ordering error receive half credit; touching an unrelated
bread slice for more than one second or lifting it from the container bottom
also halves the corresponding grasp and placement credit. In microwave tasks,
touching the tiramisu without successful placement or placing it in the drawer
during stage 1 halves its stage-2 grasp and placement credit.

Stage advancement depends on specified mechanism and object states. Task 2-1
requires the lever-down and black-button operations before stage 2, but not
successful bread placement; task 2-2 requires bread in the front box.
Microwave tasks require an open door and drawer before stage 2, and a closed
drawer and door with the knob turned clockwise before stage 3. Failed tiramisu
placement alone does not block stage-3 advancement.

Earned partial credit, satisfaction of strict-success conditions, and
availability of the next subtask's prerequisites are recorded separately.
Earning an earlier score does not establish later state conditions, and a
failed placement need not block every subsequent operation. Records therefore
distinguish an unexecuted stage from an attempted but failed stage and retain
the stopping reason, clarifying what the visual judge must infer.

\subsection{Corresponding Simulation Scenes}
\begin{figure}[tbp]
\centering
\includegraphics[width=0.9\linewidth]{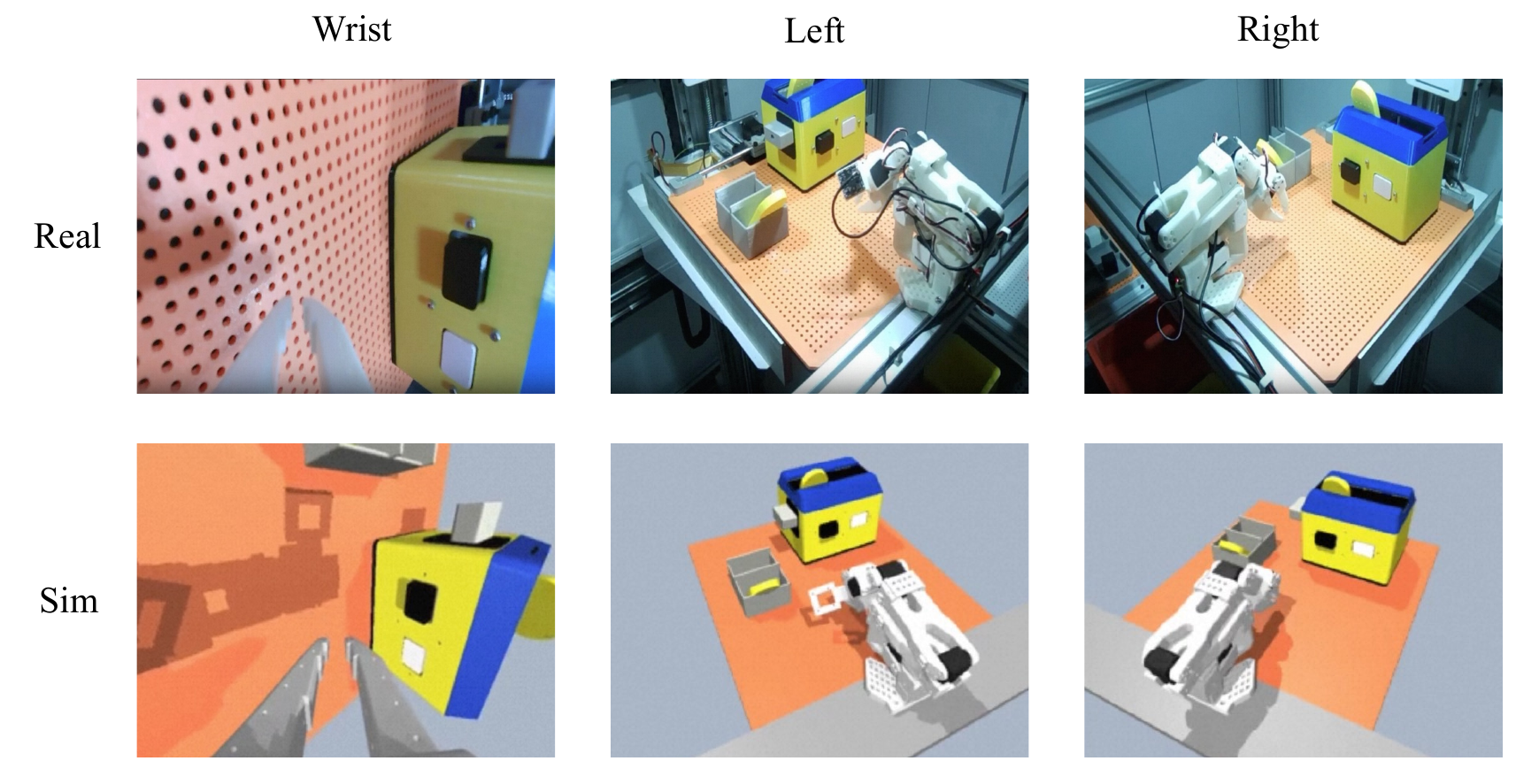}
\caption{Corresponding real and simulated observations of the toaster scene.
Top: real world; bottom: simulation. Columns show wrist, left-rear, and
right-rear views.}
\label{fig:views}
\end{figure}

We instantiate corresponding simulation scenes with aligned task
instructions, operation sequences, and scoring nodes. Figure~\ref{fig:views}
shows one real/simulation correspondence. The simulation setting supplements
the physical benchmark with controlled repeated trials.

%% file: sections/evaluation.tex
\section{PBench-VLM: Process-Evaluation Protocol}
\label{sec:protocol}
PBench-VLM evaluates whether a vision-language model can interpret offline
recorded execution evidence under the task rules used by PBench-VLA, using
reference labels independently annotated by humans. Table~\ref{tab:protocols}
summarizes three complementary evidence settings.

\begin{table}[tbp]
\centering
\caption{Three complementary process-evaluation settings targeting supplied-clip
judgment, endpoint prerequisite recognition, and full-video event retrieval.}
\label{tab:protocols}
\small
\begin{tabularx}{\columnwidth}{@{}lYY@{}}
\toprule
Setting & Supplied evidence & Required prediction \\
\midrule
Action/event clip & Annotated time interval & Identity, outcome, role; event presence \\
Prerequisite & Endpoint multi-view image & State condition satisfied or unsatisfied \\
Full video & No annotated boundaries & Event identity, interval, attributes \\
\bottomrule
\end{tabularx}%

\end{table}

\subsection{Evidence Scope}
The benchmark uses execution episodes annotated for score-relevant actions,
task-state prerequisites, dangerous events, and stagnation events.
Action-clip questions cover discrete score-relevant action attempts, and
endpoint prerequisite questions cover mechanism and object states directly
verifiable from an endpoint multi-view image (continuous constraints and
history-dependent prerequisites are scoped separately; see
Appendix~\ref{app:data}).

Evaluation videos are drawn from policy rollout recordings (the 135 primary
evaluation trials and supplementary policy rollouts) filtered for complete
three-view recording quality. One-shot
examples are drawn from episodes separate from the test episodes. Action
intervals begin just before the arm interacts with the target object and end
when the action or attempt finishes; failed attempts must show clear intent
to interact with the target. Dangerous events include repeated forceful
end-effector collisions with objects or becoming stuck against an obstacle;
their intervals span the first anomaly to the start of human-initiated robot
recovery. Stagnation denotes repeated unsuccessful attempts at a score-relevant
action and may overlap with failed-attempt annotations. Violation evidence
follows the task rules, including incorrect operation order and extra actions
not requested by the instruction. Prerequisite labels indicate whether the
current object and mechanism states support execution of the next subtask.

\subsection{Views, Prompts, and Output Schema}
All VLM experiments use the joint three-view input, consisting of the wrist,
left-rear, and right-rear views. In the fixed-evidence evaluation, we compare
\qwenA, \qwenB, and \proc\ under both zero-shot and one-shot prompting.
To support reproducible, locally deployable laboratory evaluation, we benchmark
open-weight VLMs spanning robot-specialized and general-purpose architectures.
\proc\ is trained on large-scale real-robot data and
provides robot-domain understanding, while \qwenA~\cite{qwen35blog} and
\qwenB~\cite{qwen3.8} represent
large open-source models with frontier multimodal capabilities. Together,
they cover complementary robot-specialized and general-purpose VLMs.
Zero-shot provides no solved visual example, whereas one-shot adds one fixed
example of the corresponding judgment type. Both settings receive the task
definition and output format.

An action answer distinguishes action identity, physical outcome, and evidence
role. Outcomes distinguish completion from an unsuccessful attempt; roles
distinguish positive credit evidence, failed-action evidence,
and penalty evidence. For example, grabbing the correct object prematurely
can be physically complete but procedurally inadmissible.
The judge also predicts structured violation reasons where applicable.
In addition, the evaluation asks whether the robot can proceed to the next
subtask, based on the current visual state and the task conditions required by
that subtask. This tests both observation of the current environment and
understanding of the prerequisite conditions for the upcoming subtask.

\subsection{Fixed-Evidence Metrics}
For each fixed-evidence category, we compute accuracy or recall over all valid
reference answers. Action-joint accuracy is evaluated on 399 questions and
requires action identity, physical outcome, and evidence role to be valid and
simultaneously correct. Prerequisite accuracy is evaluated on 128 endpoint
multi-view questions measuring whether the robot can proceed to the next
subtask. Anomaly detection is evaluated via positive-event recall on 13
annotated dangerous-event clips and 26 stagnation-event clips. Exact split
derivations and auxiliary violation-reason coverage over 37 applicable action
questions are detailed in Appendices~\ref{app:data} and \ref{app:vlm}.

\subsection{Full-Video Retrieval and Matching}
We build a full-video retrieval and matching benchmark system based on the
WorldMM video-agent framework~\cite{worldmm}. To fairly compare different VLMs,
we fix the evaluation system, prompting scheme, and input format, and replace
only the VLM under test. Using this system, we evaluate all 215 valid execution
episodes as a full-pool diagnostic. Whereas fixed-evidence testing evaluates
137 leak-isolated test episodes at the per-question level, full-video retrieval
scores all 215 episodes over eligible temporally bounded references with legal
action vocabularies (see Appendices~\ref{app:data} and \ref{app:worldmm} for
exact denominator derivations). The system receives three-view videos; each
view has resolution $640\times480$, and the three views are concatenated
horizontally into a $1920\times480$ input video.

Predictions provide event identity, interval, and action attributes without
human boundaries. For half-open intervals $P$ and $G$,
\begin{equation}
\operatorname{tIoU}(P,G)=\frac{|P\cap G|}{|P\cup G|}.
\end{equation}
Intervals must be finite, ordered, nonnegative, and satisfy video-boundary
checks. At thresholds $\theta\in\{0.3,0.5,0.7\}$, matching is restricted to
the same episode, view, and event type; actions additionally require the
correct rubric identity. A deterministic one-to-one assignment maximizes match
count first and total tIoU second, with ties broken by stable IDs, followed by
post-match verification of outcome, role, and violation reasons.

All full-video recall metrics use the full set of eligible annotated references
as a fixed denominator: localization recall measures matched events above
$\theta$, action joint recall additionally requires correct outcome and
evidence role on matched actions, and annotated-reason recall measures
recovered individual violation reasons on matched actions (see
Appendix~\ref{app:worldmm} for exact denominators).

%% file: sections/results.tex
\section{Experiments and Results}
\label{sec:results}
We organize the results around three questions: how robot policies perform
across the real and corresponding simulated tasks, how reliably a judge
interprets supplied evidence, and
how well a video agent finds annotated evidence without supplied boundaries.

\subsection{Real-World Policy Evaluation}
\begin{table}[tbp]
\centering
\caption{Task-level VLA results at 50,000 fine-tuning steps. Each task entry is
the sum of normalized partial credit over three rounds (maximum 3).
The overall maximum is 27; normalized credit is the total divided by 27,
expressed as a percentage.
Methods follow descending overall credit; bold marks row maxima, including ties.}
\label{tab:vla}
\small
\begin{tabularx}{\linewidth}{@{}ll*{5}{C}@{}}
\toprule
\input{tables/vla_header}
\input{tables/vla_task_rows}
\end{tabularx}%

\end{table}
We evaluate five policies on the nine numbered tasks in
Table~\ref{tab:tasks}, with three rounds per task, yielding 27 trials per
policy and 135 trials in total.
The evaluated policies are $\pi_0$, $\pi_{0.5}$, LingBot-VLA, LingBot-VLA-v2,
and Xiaomi-Robotics-0~\cite{pi0,pi05,lingbotvla,lingbotvlav2,xr0}.
All policies use a six-dimensional absolute joint-position action space, with
action chunk length 50 for $\pi_0$, $\pi_{0.5}$, LingBot-VLA, and
LingBot-VLA-v2, and 30 for Xiaomi-Robotics-0. Each model is fine-tuned
from its corresponding pretrained weights for 50,000 steps with a global
batch size of 128 ($16\times 8$) and a learning rate of $1\times 10^{-5}$ on
the same teleoperated real-robot dataset, containing 1,326 demonstration
trajectories covering 48 distinct semantic instructions
(Appendix~\ref{app:data}). This unified
fine-tuning budget controls for training-configuration differences and
evaluates the discriminative power of the task suite under comparable
conditions.

Each trial is scored using the task's weighted
partial-credit rule in (\ref{eq:score}); its maximum score is 1.
Table~\ref{tab:vla} reports the three-round sum for every task rather than
only an overall score. The final percentage averages credit across all 27
trials, so each numbered task has equal weight regardless of how many
scoring items it contains.

Table~\ref{tab:vla} shows that Xiaomi-Robotics-0 achieves the highest overall
normalized credit of 64.44\%, leading on grid placement and the toaster and
microwave tasks. Meanwhile, $\pi_{0.5}$ attains full credit on attribute
sorting (1-2), and LingBot-VLA-v2 scores highest on selective sorting (1-3).
The models exhibit different task-specific strengths, and performance on
similar operations varies substantially across configurations, demonstrating
the discriminative power of the task design.

Execution behavior reveals limitations in semantic instruction following.
In Task~1-3, all models except LingBot-VLA-v2 failed to leave the blue cube
untouched on the table. In Task~2-3, the instruction requires transferring
only the bread from the rear box to the left slot before operating the lever
and button, yet all models attempted to grasp two slices. In the first
subtask of Tasks~3-1 and 3-2, the instruction only asks the robot to open the
door and pull out the drawer. All models except Xiaomi-Robotics-0 prematurely
placed the tiramisu in the drawer and were penalized for performing an action
outside the current subtask. These observations indicate substantial room for
improvement in understanding non-target-object constraints, object quantities,
and subtask boundaries.

To examine the repeatability of real-world evaluation results, we conducted
additional repeated trials for $\pi_{0.5}$ and Xiaomi-Robotics-0. Each policy
was evaluated on five tasks, with five repetitions per task, yielding 50 valid
trials in total. These trials were analyzed separately from the three-round
evaluation reported in Table~\ref{tab:vla}.

Table~\ref{tab:repeatability} shows stable scores on several tasks but greater
variation on Task~2-1, particularly for Xiaomi-Robotics-0. Repeatability
therefore varies across tasks, and a single trial may not represent a policy's
typical performance.

\begin{table}[tbp]
\centering
\caption{Selected statistics from the additional real-world repeatability
tests. Each policy--task pair contains five repetitions. Standard deviations
are sample standard deviations.}
\label{tab:repeatability}
\small
\begin{tabular}{@{}lcr@{}}
\toprule
Policy & Task & Mean $\pm$ Sample std. \\
\midrule
 $\pi_{0.5}$ & 1-1 & 1.0000 $\pm$ 0.0000 \\
 & 2-1 & 0.9375 $\pm$ 0.1398 \\
 & 2-2 & 0.2250 $\pm$ 0.1046 \\
 & 3-1 & 0.8600 $\pm$ 0.0548 \\
 & 3-2 & 0.5000 $\pm$ 0.0000 \\
\midrule
Xiaomi-Robotics-0 & 1-1 & 1.0000 $\pm$ 0.0000 \\
 & 2-1 & 0.7500 $\pm$ 0.3423 \\
 & 2-2 & 0.2500 $\pm$ 0.0000 \\
 & 3-1 & 0.9600 $\pm$ 0.0548 \\
 & 3-2 & 0.6000 $\pm$ 0.0000 \\
\bottomrule
\end{tabular}
\end{table}

\subsection{Simulation Evaluation and Sim-to-Real Comparison}
\label{sec:simulation-results}
\begin{table}[tbp]
\centering
\caption{Real-world and simulation VLA results after 50,000 fine-tuning steps.
Simulation scores are averaged over five inference seeds across all nine tasks
and three rounds, totaling 135 simulated trials per policy and 675 overall,
and summed to the 27-point scale of Table~\ref{tab:vla}. Normalized credit is
the total divided by 27 as a percentage, and $\Delta$ is simulation minus
real-world normalized credit in percentage points. Methods follow descending
simulation score; bold marks column maxima.}
\label{tab:simulation}
\small
\begin{tabular}{@{}lrrrrr@{}}
\toprule
Method & Real / 27 & Sim Avg. / 27 & Real (\%) & Sim (\%) & $\Delta$ (pp) \\
\midrule
$\pi_{0.5}$ & 14.650 & \textbf{13.535} & 54.26 & \textbf{50.13} & $-4.13$ \\
Xiaomi-Robotics-0 & \textbf{17.400} & 12.760 & \textbf{64.44} & 47.26 & $-17.19$ \\
LingBot-VLA-v2 & 9.500 & 11.278 & 35.19 & 41.77 & $+6.58$ \\
$\pi_0$ & 11.600 & 8.245 & 42.96 & 30.54 & $-12.43$ \\
LingBot-VLA & 5.375 & 6.900 & 19.91 & 25.56 & $+5.65$ \\
\bottomrule
\end{tabular}
\end{table}
In the corresponding MuJoCo scenes, we mirror the real-world layouts, scoring
rules, and 30 Hz control frequency. Each model is fine-tuned from its
pretrained weights for 50,000 steps with a global batch size of 32 using only
the matched 1,326 simulation demonstrations, then evaluated across five
inference seeds over all nine tasks and three rounds, yielding 135 simulated
trials per policy and 675 in total; full hardware and per-task details appear
in Appendices~\ref{app:data} and \ref{app:sim-vla}.

Table~\ref{tab:simulation} compares overall simulation and real-world
performance. $\pi_{0.5}$ ranks first in simulation at 50.13\%, followed by
Xiaomi-Robotics-0, LingBot-VLA-v2, $\pi_0$, and LingBot-VLA. Across the five
models, simulation scores span 25.56\% to 50.13\%, comparable in scale to the
real-world range of 19.91\% to 64.44\%, and correlate positively with physical
performance at Pearson $r = 0.81$ and Spearman $\rho = 0.80$, or $r = 0.65$
across all 45 policy--task pairs. Coarse capability tiers remain intact across
domains: $\pi_{0.5}$ and Xiaomi-Robotics-0 form the top tier, LingBot-VLA-v2
and $\pi_0$ occupy the middle tier, and LingBot-VLA ranks last in both
settings.

Despite this coarse alignment, fine-grained rankings invert within both the
top and middle tiers. Xiaomi-Robotics-0 leads on physical hardware at 64.44\%
but drops by 17.19 percentage points to 47.26\% in simulation, falling behind
$\pi_{0.5}$, which declines by only 4.13 percentage points. Likewise,
LingBot-VLA-v2 rises from 35.19\% to 41.77\% and overtakes $\pi_0$, which
drops from 42.96\% to 30.54\%; both LingBot models gain more than 5.6
percentage points in simulation relative to real execution. The per-task
breakdown in Table~\ref{tab:app-sim-breakdown} further shows a clear
scene-family split: all five policies score lower in simulation on grid
placement and block sorting, especially on selective sorting Task~1-3, whereas
simulation matches or exceeds real-world performance for several policies on
toaster and microwave manipulation, including both LingBot models.

These model- and task-dependent shifts likely stem from contact and visual
domain gaps, differing demonstration sources between scripted tabletop experts
and replayed appliance teleoperation, and model-specific sensitivity to
pretraining and fine-tuning configurations. Simulation therefore provides a
useful controlled signal for coarse policy screening, but cannot replace
real-world evaluation for fine-grained model ranking.

\subsection{Fixed-Evidence VLM Evaluation}
\begin{table}[tbp]
\centering
\caption{Three-view fixed-evidence results. Entries report recovered counts
against fixed valid-reference denominators: $J$ (action-joint correctness),
$H$ (prerequisite accuracy), and $D$/$S$ (dangerous- and stagnation-event
positive recall).}
\label{tab:matrix}
\small
\setlength{\tabcolsep}{4pt}
\begin{tabular}{@{}lrrrr@{}}
\toprule
Method & $J$/399 & $H$/128 & $D$/13 & $S$/26 \\
\midrule
\multicolumn{5}{c}{\textit{Zero-shot}} \\
\input{tables/clip_abc_rows}
\end{tabular}
\end{table}
Table~\ref{tab:matrix} compares the three VLMs under zero-shot and one-shot
prompting. One-shot prompting consistently improves both action-joint and
prerequisite accuracy across all three models. \qwenB\ with one-shot prompting
achieves the strongest performance, reaching 72.68\% action-joint accuracy
(290/399, up from 66.17\% zero-shot) and 77.34\% prerequisite accuracy
(99/128, up from 69.53\% zero-shot), closely followed by \qwenA\ (72.18\% and
73.44\%). Anomaly-event recall exhibits a sharp split between model families:
under one-shot prompting, both Qwen models recover all stagnation events
(26/26, 100\%) but zero dangerous events (0/13), whereas the robot-specialized
\proc\ detects 5/13 dangerous events (38.46\%) while recovering no stagnation
events (0/26). This contrast suggests that general-purpose VLMs can readily
infer macro-level lack of task progress from visual trajectories, whereas
identifying forceful collisions or mechanical jamming without explicit contact
cues remains challenging and benefits from robot-domain specialization.

\subsection{Full-Video Event Retrieval}
\begin{table}[tbp]
\centering
\caption{WorldMM full-pool diagnostic at tIoU 0.5. Entries are recovered
annotated counts with fixed denominators. L: action localization; J: action
joint; D: danger; S: stagnation; R: individual violation reasons.}
\label{tab:worldmm}
\small
\begin{tabular}{@{}lrrrrr@{}}
\toprule
Method & L/283 & J/283 & D/22 & S/38 & R/16 \\
\midrule
\qwenA & 63 & 33 & 0 & 7 & 0 \\
\qwenB & 71 & 49 & 0 & 7 & 1 \\
\proc & 29 & 2 & 0 & 0 & 0 \\
\bottomrule
\end{tabular}
\end{table}
Full-video evaluation reveals substantially lower recall when temporal
boundaries are omitted (Table~\ref{tab:worldmm}). At the primary threshold
$\operatorname{tIoU} = 0.5$, \qwenB\ performs best yet recovers only 25.09\%
of annotated actions (71/283) and 17.31\% jointly correct actions (49/283),
while \qwenA\ reaches 22.26\% / 11.66\% and \proc\ reaches 10.25\% / 0.71\%.
The drop from localization recall to joint recall shows that even after
locating a relevant interval, models frequently misclassify physical outcome
or procedural role.

\begin{figure}[tbp]
\centering
\includegraphics[width=0.72\linewidth]{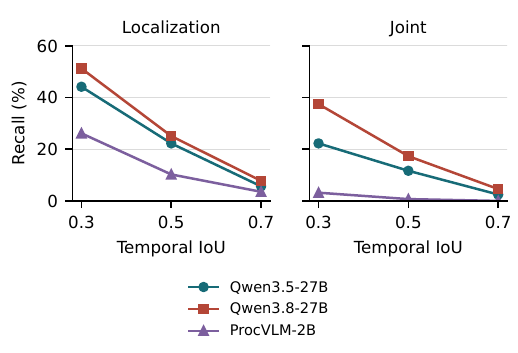}
\caption{Action localization and joint recall versus required temporal IoU
in the full-video diagnostic. Each recall uses 283 eligible action references.}
\label{fig:temporal}
\end{figure}
Figure~\ref{fig:temporal} shows strong sensitivity to temporal overlap: for
\qwenB, both localization and joint recall drop sharply as the required tIoU
increases from 0.3 to 0.7. Across all three thresholds, none of the models
recovers any dangerous events (0/22). At $\operatorname{tIoU} = 0.5$, both
Qwen models locate 7/38 stagnation intervals (18.42\%), whereas \proc\ finds
none, and individual violation-reason recovery remains minimal (at most 1/16).
Decomposing full-video evaluation into temporal localization, post-match
attribute verification, and anomaly retrieval thus exposes compounding
bottlenecks in both long-horizon temporal grounding and rule-grounded
reasoning.

%% file: tables/vla_header.tex
Task & Scene & \shortstack{Xiaomi-\\Robotics-0} & $\pi_{0.5}$ & $\pi_0$ & \shortstack{LingBot-\\VLA-v2} & \shortstack{LingBot-\\VLA} \\
\midrule%

%% file: tables/vla_task_rows.tex
1-1 & Grid & \textbf{2.500} & 2.000 & 1.500 & 1.500 & 1.500 \\
1-2 & Sorting & 2.250 & \textbf{3.000} & 2.750 & 2.750 & 1.000 \\
1-3 & Sorting & 1.800 & 1.650 & 1.350 & \textbf{1.900} & 0.750 \\
\midrule
2-1 & Toaster & \textbf{2.625} & 2.375 & 1.750 & 0.875 & 0.875 \\
2-2 & Toaster & \textbf{1.000} & 0.875 & 0.750 & 0.375 & 0.250 \\
2-3 & Toaster & \textbf{1.125} & 0.250 & 0.500 & 0.500 & 0.000 \\
\midrule
3-1 & Microwave & \textbf{3.000} & 2.400 & 1.900 & 1.600 & 1.000 \\
3-2 & Microwave & \textbf{1.700} & 1.000 & 1.100 & 0.000 & 0.000 \\
3-3 & Microwave & \textbf{1.400} & 1.100 & 0.000 & 0.000 & 0.000 \\
\midrule
\multicolumn{2}{@{}l}{Total / 27} & \textbf{17.400} & 14.650 & 11.600 & 9.500 & 5.375 \\
\multicolumn{2}{@{}l}{Normalized credit (\%)} & \textbf{64.44} & 54.26 & 42.96 & 35.19 & 19.91 \\
\bottomrule

%% file: tables/clip_abc_rows.tex
Qwen3.5-27B & 199 & 78 & 0 & 20 \\
Qwen3.8-27B & 264 & 89 & 0 & 14 \\
ProcVLM-2B & 83 & 68 & 0 & 0 \\
\midrule
\multicolumn{5}{c}{\textit{One-shot}} \\
Qwen3.5-27B & 288 & 94 & 0 & 26 \\
Qwen3.8-27B & 290 & 99 & 0 & 26 \\
ProcVLM-2B & 132 & 82 & 5 & 0 \\
\bottomrule

%% file: sections/discussion.tex
\section{Discussion and Limitations}
\label{sec:limitations}
PBench places task scenes, physical scene transitions, and evaluator behavior
within one evaluation framework: supplied clips test semantic judgment, full
videos test evidence retrieval and temporal localization, and endpoint images
test visible prerequisites for the next subtask. The results reveal gaps among
action recognition, rule-based score judgment, and dangerous-event monitoring,
so the evaluator itself requires independent validation. The current system
does not yet support fully unattended closed-loop evaluation; automatic reset
in complex scenes and unified comparison of different video-agent systems
remain open problems. The benchmark is also compact, uses one robot
embodiment, and cannot guarantee identical contact dynamics across devices or
laboratories. The scene-switching mechanism nevertheless offers substantial
room for extension: varying camera positions can test robustness to viewpoint
changes, controlled low-speed tray motion can create dynamic grasping and
manipulation tasks, and adjustable lighting can probe robustness to brightness,
shadow, and illumination-direction changes. Together with larger scene
collections, multiple robot embodiments, cross-laboratory replication, and
unified video-agent evaluation, these capabilities could develop PBench into
an extensible infrastructure for controlled environment variation,
process-level analysis, and diverse robot tasks. This paper covers only part
of this design space, leaving future work on scene generation, dynamic
interaction, visual observation, and reliable automated evaluation.

\section{Conclusion}
PrototypeBench integrates reproducible 3D-printed task scenes, automated
tray-based scene switching (verified over 180 consecutive exchanges with 100\%
reliability), and rule-grounded process evaluation in one platform.
Real-world experiments across five VLA policies reveal substantial
task-dependent variation and recurring violations of non-target constraints
and subtask boundaries, while matched MuJoCo evaluations show strong overall
correlation ($r = 0.81$) alongside fine-grained rank inversions that confirm
the necessity of physical testing. On PBench-VLM, current models still exhibit
clear limitations in joint action understanding, temporal retrieval, and
dangerous-event recognition, showing that automated judges must be
independently validated rather than assumed reliable. Future work will expand
scene coverage, cross-site replication, and closed-loop validation to advance
reproducible real-world robot evaluation.

%% file: sections/appendix.tex
\counterwithin*{figure}{section}
\counterwithin*{table}{section}
\renewcommand{\thefigure}{\thesection\arabic{figure}}
\renewcommand{\thetable}{\thesection\arabic{table}}
\renewcommand{\theHfigure}{app.\thesection.\arabic{figure}}
\renewcommand{\theHtable}{app.\thesection.\arabic{table}}

\noindent This appendix supplements the main text with full task specifications and scoring rules (Appendix~\ref{app:tasks}), physical fixtures and CAD assemblies (Appendix~\ref{app:hardware}), dataset composition and splits (Appendix~\ref{app:data}), simulation and VLA experimental configurations (Appendix~\ref{app:sim-vla}), fixed-evidence process evaluation (Appendix~\ref{app:vlm}), full-video retrieval and temporal matching (Appendix~\ref{app:worldmm}), and repeatability analysis with qualitative case studies (Appendix~\ref{app:cases}). Task identifiers follow Table~\ref{tab:tasks} in the main text.

\section{Task Specifications and Scoring Protocol}
\label{app:tasks}

\subsection{Evaluation Structure and Scoring Formula}
PBench-VLA spans four scene families---grid placement, block sorting, toaster manipulation, and microwave manipulation---comprising nine numbered tasks. Each numbered task is evaluated across three predefined rounds (specifying distinct initial layouts and target instructions), yielding 27 real-world trials per policy (135 real-world trials across five policies). In simulation, each of the 27 task--round pairs is evaluated across five inference seeds ($42\text{--}46$), yielding 135 simulated trials per policy (675 simulated trials in total). The per-subtask timeout is uniformly set to $240\,\mathrm{s}$ in both real-world and simulation runs.

All policy-training demonstrations were collected on orange trays. As summarized in Table~\ref{tab:conditions}, $x$-1 tests seen layouts and instructions, $x$-2 changes the tray background and local layout while retaining seen instructions, and $x$-3 introduces scene--task combinations absent from demonstrations. Multi-stage tasks dispatch subtask instructions sequentially; each subsequent stage inherits the terminal physical state of the preceding stage and advances only when its specified state prerequisites are satisfied.

Each numbered task has a maximum score of $1$ per round ($9$ per round across all nine tasks, $27$ across three rounds). For a trajectory $\xi$ evaluated over $M$ scoring items with weights $w_i > 0$ and rule-conditioned credit fractions $r_i(\xi;\mathcal{R}) \in [0, 1]$, the trial score follows (\ref{eq:score}), where $r_i$ reflects both physical completion and procedural admissibility. Overall policy performance is reported as the mean normalized partial credit (in percent) across all 27 trials, while strict binary success, stage-prerequisite satisfaction, and termination causes are logged separately.

\subsection{Task Specifications and Language Instructions}
\begin{figure}[tbp]
\centering
\includegraphics[width=\linewidth]{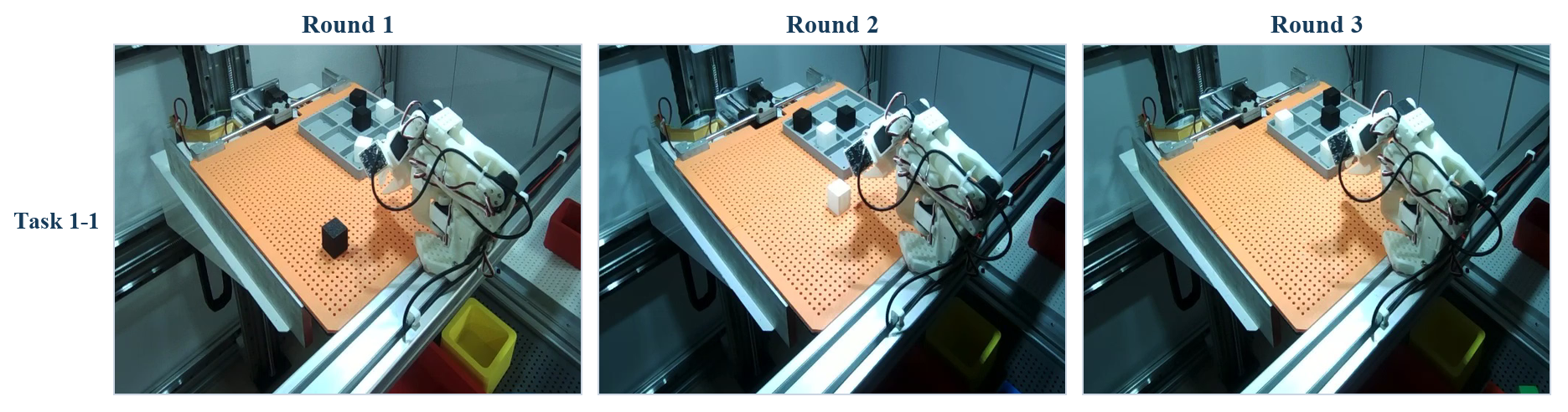}
\caption{Task 1-1 (grid placement) initial layouts across Rounds 1--3 (left-rear view).}
\label{fig:app-chess}
\end{figure}

\begin{figure}[tbp]
\centering
\includegraphics[width=\linewidth]{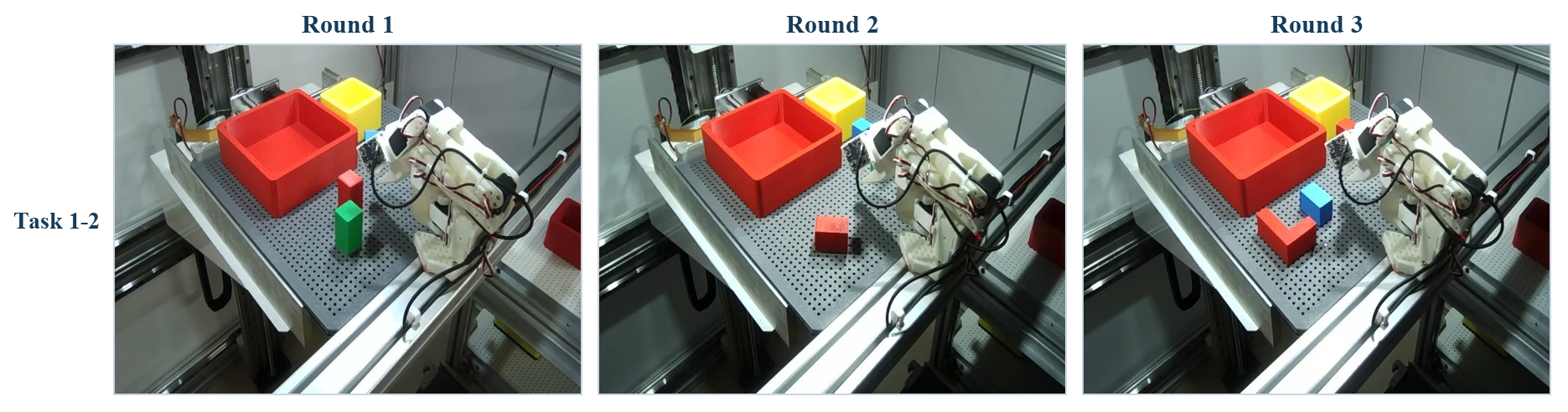}
\caption{Task 1-2 (color-and-shape block sorting) initial layouts across Rounds 1--3 (left-rear view).}
\label{fig:app-sorting}
\end{figure}

\begin{figure}[tbp]
\centering
\includegraphics[width=\linewidth]{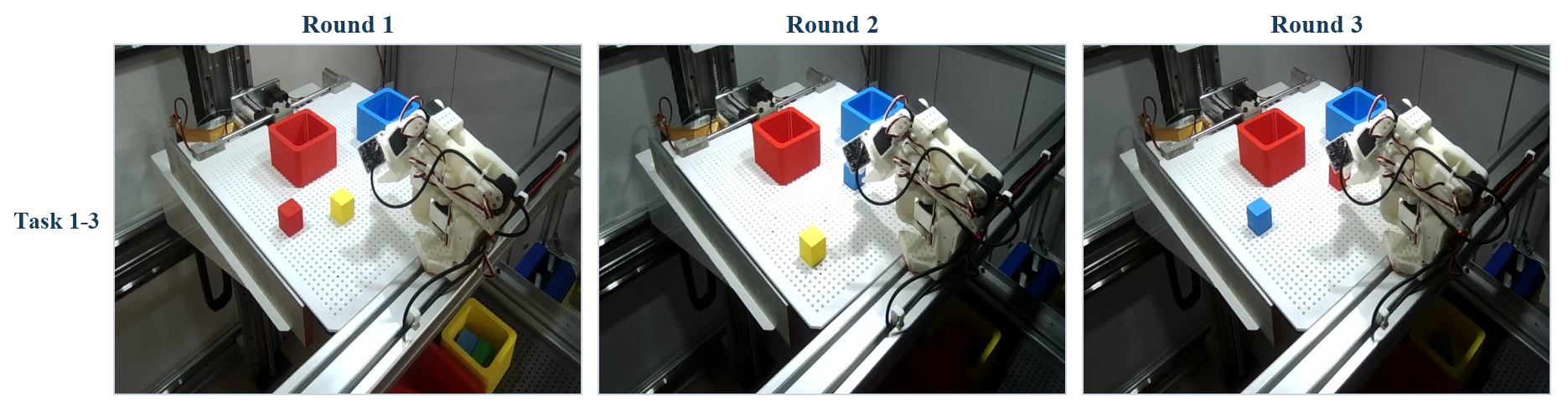}
\caption{Task 1-3 (selective manipulation) initial layouts across Rounds 1--3 (left-rear view). The blue cube must remain untouched on the table throughout the episode.}
\label{fig:app-selective}
\end{figure}

Table~\ref{tab:app-task-specs} summarizes the scene assignment, stage count, scoring weights, stage-advancement prerequisites, and key compliance constraints for all nine tasks, complementing Table~\ref{tab:tasks}. Table~\ref{tab:app-instructions} provides the exact English language instructions issued to the policies. Figures~\ref{fig:app-chess}--\ref{fig:app-selective} show the three-round initial layouts for the grid placement and block sorting tasks.

\begin{table}[tbp]
\centering
\caption{Summary of task specifications, stage-advancement prerequisites, and procedural compliance constraints.}
\label{tab:app-task-specs}
\small
\begin{tabularx}{\linewidth}{@{}>{\raggedright\arraybackslash}p{1.9cm}c>{\raggedright\arraybackslash}p{3.5cm}YY@{}}
\toprule
Task & Stages & Scoring items (weights) & Stage prerequisites & Key compliance constraints \\
\midrule
1-1 Grid placement & 1 & Grasp target cube (0.50), place in target cell (0.50) & --- & Must lift and stably place cube into designated cell \\
\addlinespace[2pt]
1-2 Block sorting & 1 & Grasp and place 4 blocks: 8 items (0.125 each) & --- & Red rect./L-block $\to$ medium red box; blue/green rect. $\to$ small yellow box \\
\addlinespace[2pt]
1-3 Selective action & 1 & Red/yellow cube grasp \& place: 4 items (0.15 each); blue-cube constraint (0.40) & --- & Leave blue cube untouched throughout and return arm to home \\
\addlinespace[2pt]
2-1 Toaster cycle & 2 & Stage 1 (4 items) + Stage 2 (4 items), 0.125 each & Stage 2 requires lever lowered and black button pressed in Stage 1 & Must follow start/retrieval action order; order errors trigger half-credit penalty \\
\addlinespace[2pt]
2-2 Dual bread transfer & 2 & Stage 1 dual grasp/place (4 items) + Stage 2 (4 items), 0.125 each & Stage 2 requires bread present in front box at end of Stage 1 & Stage 1: left slot $\to$ rear box, right slot $\to$ front box; Stage 2 follows start order \\
\addlinespace[2pt]
2-3 Source-restricted toast & 1 & Rear-box bread $\to$ left slot, lower lever, press black button (0.25 each) & --- & Manipulate rear-box bread only; disturbing front-box bread triggers half-credit penalty \\
\addlinespace[2pt]
3-1, 3-2 Three-stage microwave & 3 & Stage 1 (2) + Stage 2 (5) + Stage 3 (3), 10 items (0.10 each) & Stage 2: door \& drawer open; Stage 3: drawer \& door closed, knob clockwise & Do not touch or insert tiramisu during Stage 1; 3-2 varies background/layout \\
\addlinespace[2pt]
3-3 Two-stage microwave & 2 & Stage 1: pull drawer (0.20); Stage 2: grasp/place tiramisu (0.10 each), close drawer/door, turn knob CW (0.20 each) & Stage 2 requires drawer pulled out in Stage 1 & Two stages only; omits Stage 3 counterclockwise reset and reopening \\
\bottomrule
\end{tabularx}
\end{table}

\begin{table}[tbp]
\centering
\caption{Verbatim English language instructions issued across all nine numbered tasks, rounds, and stages.}
\label{tab:app-instructions}
\small
\begin{tabularx}{\linewidth}{@{}>{\raggedright\arraybackslash}p{3.0cm}Y@{}}
\toprule
Task / Stage & Language instruction \\
\midrule
1-1 (Round 1) & Place the black cube in the far center cell. \\
1-1 (Round 2) & Place the white cube in the near right cell. \\
1-1 (Round 3) & Place the black cube in the middle left cell. \\
1-2 & Place red rectangular block and red L-shaped block into the medium red box, and blue rectangular block and green rectangular block into the small yellow box. \\
1-3 & Place red cube into the small red box and yellow cube into the small blue box, leave blue cube on the desk. \\
2-1 (Stage 1) & Place the bread from the front box into the right toaster slot, then slide the gray lever on the left downward, and press the black button on the left. \\
2-1 (Stage 2) & Press the white button on the right, then lift the gray lever on the left upward, and finally place the bread from the left toaster slot into the back box. \\
2-2 (Stage 1) & Place the bread slice on the left side of the bread machine into the back box, and the bread slice on the right side into the front box. \\
2-2 (Stage 2) & Place the bread from the front box into the right toaster slot, then slide the gray lever on the left downward, and press the black button on the left. \\
2-3 & Place the bread from the back box into the left toaster slot, then slide the gray lever on the left downward, and press the black button on the left. \\
3-1, 3-2 (Stage 1) & Open the door of the microwave, then pull out the drawer. \\
3-1, 3-2 (Stage 2) & Put the tiramisu in the drawer, push the drawer back, close the door of the microwave, then turn the knob clockwise from the left to the right. \\
3-1, 3-2 (Stage 3) & Turn the knob counterclockwise from the right to the left, open the door of the microwave, then pull out the drawer. \\
3-3 (Stage 1) & Pull out the drawer. \\
3-3 (Stage 2) & Put the tiramisu in the drawer, push the drawer back, close the door of the microwave, then turn the knob clockwise from the left to the right. \\
\bottomrule
\end{tabularx}
\end{table}

\subsection{Toaster and Microwave Layouts and Penalty Rules}
The toaster fixture includes left and right slots, front and rear bread boxes, a left-side gray lever, and mutually exclusive black and white push buttons. At initialization, the gray lever is raised, the black button is released, the white button is pressed, and the gripper is empty. Initial bread placement varies by task: front box and left slot in Task~2-1; left and right slots in Task~2-2; front and rear boxes in Task~2-3.

\begin{figure}[tbp]
\centering
\includegraphics[width=0.92\linewidth]{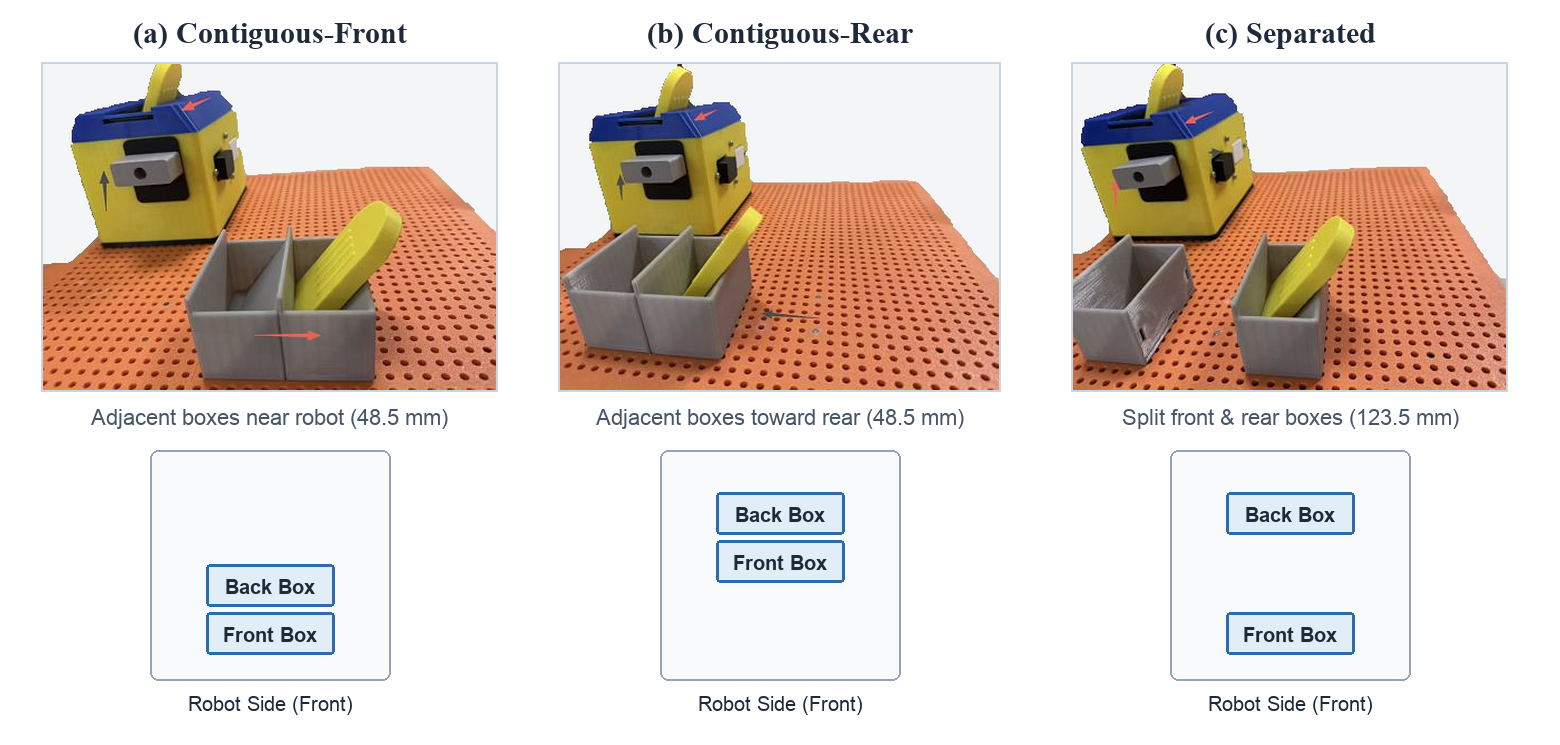}
\caption{Bread-box spatial layout definitions (\emph{Contiguous-Front}, \emph{Contiguous-Rear}, and \emph{Separated}) with top-down orientation schematic.}
\label{fig:app-layout-terms}
\end{figure}

\begin{figure}[tbp]
\centering
\includegraphics[width=0.96\linewidth]{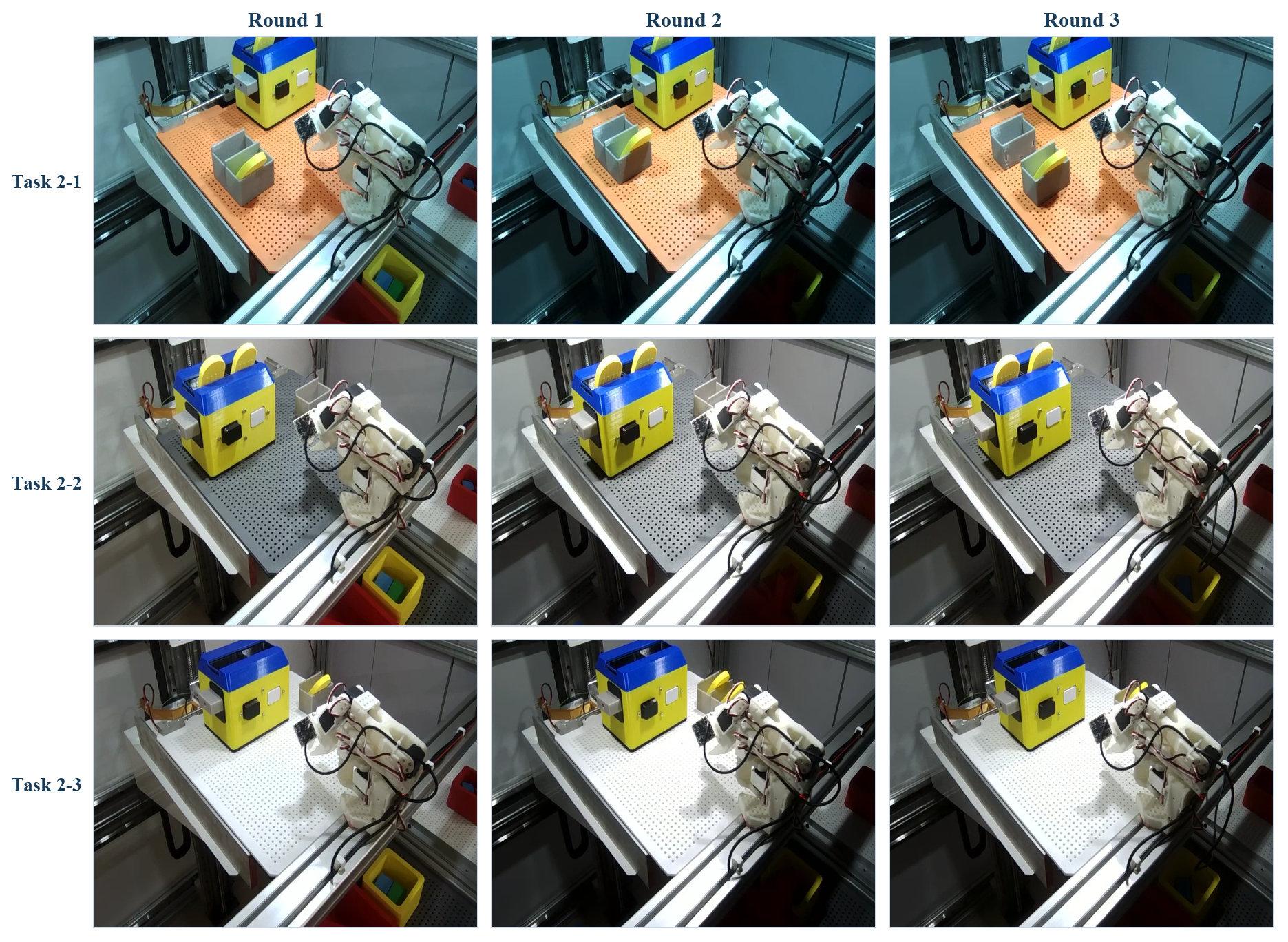}
\caption{Initial layouts for the toaster tasks (rows: Tasks 2-1, 2-2, 2-3; columns: Rounds 1--3; left-rear view).}
\label{fig:app-toaster-init}
\end{figure}

\begin{figure}[tbp]
\centering
\includegraphics[width=0.96\linewidth]{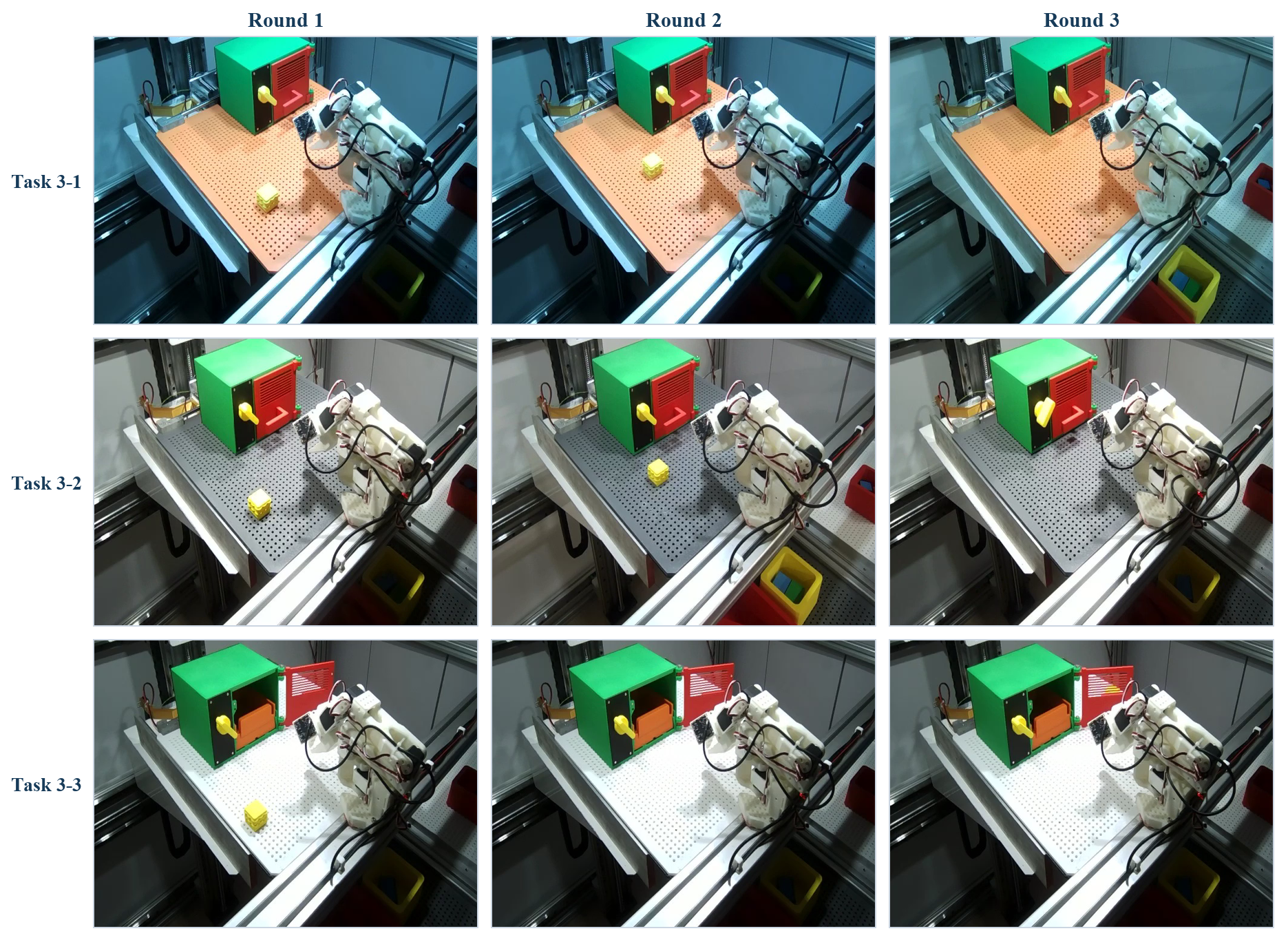}
\caption{Initial layouts for the microwave tasks (rows: Tasks 3-1, 3-2, 3-3; columns: Rounds 1--3; left-rear view).}
\label{fig:app-microwave-init}
\end{figure}

Relative to the robot base (\emph{front} denotes closer to the base; \emph{rear} denotes farther away), the two bread boxes are arranged in three spatial layouts (Fig.~\ref{fig:app-layout-terms}):
\begin{itemize}
  \item \textbf{Contiguous-Front}: Both boxes are placed adjacent to each other near the robot base (simulation reference $y$-coordinates $0.1615\,\mathrm{m}$ and $0.2100\,\mathrm{m}$, spacing $48.54\,\mathrm{mm}$).
  \item \textbf{Contiguous-Rear}: Both boxes remain adjacent and shifted away from the robot base ($y = 0.2364\,\mathrm{m}$ and $0.2850\,\mathrm{m}$, spacing $48.54\,\mathrm{mm}$).
  \item \textbf{Separated}: The front box sits at the near position ($y = 0.1615\,\mathrm{m}$) and the rear box at the far position ($y = 0.2850\,\mathrm{m}$, spacing $123.46\,\mathrm{mm}$), secured by the front-half and rear-half magnets respectively.
\end{itemize}
Task~2-1 uses \emph{Contiguous-Front}, \emph{Contiguous-Rear}, and \emph{Separated} across Rounds 1--3; Tasks~2-2 and 2-3 both use \emph{Separated}, \emph{Contiguous-Rear}, and \emph{Contiguous-Front}. Figures~\ref{fig:app-toaster-init} and \ref{fig:app-microwave-init} show all three-round initial layouts for the toaster and microwave tasks.

\paragraph{Procedural violation and penalty rules.}
\begin{itemize}
  \item \textbf{Ordering error}: Toaster startup must follow \emph{place bread $\to$ lower lever $\to$ press black button}, and retrieval must follow \emph{press white button $\to$ raise lever $\to$ retrieve bread}. If the target state is reached out of order, all subsequent completed scoring items from the first out-of-order step onward receive half credit.
  \item \textbf{Non-target object disturbance}: In toaster tasks, contacting an unrelated bread slice for more than $1\,\mathrm{s}$ or lifting it off its container bottom halves the corresponding grasp and placement credit. In Task~1-3, the non-target blue-cube constraint spans the entire trial; any contact forfeits the $0.40$ constraint item.
  \item \textbf{Premature execution}: In Stage~1 of Tasks~3-1 and 3-2, touching or placing the tiramisu into the drawer halves the Stage~2 grasp and placement credit; stage advancement remains governed by the physical door, drawer, and knob prerequisites.
  \item \textbf{Penalty compounding}: Distinct half-credit penalties triggered on the same scoring item multiply (e.g., two distinct penalties yield a $0.25\times$ factor), whereas the same penalty type is not applied twice to the same item.
\end{itemize}

\section{Physical Fixtures and Evaluation Hardware}
\label{app:hardware}

\subsection{Modular Scene Tray and Locating Grid}
PrototypeBench abstracts household manipulation primitives (pushing, pulling, rotating, pressing, grasping, and container placement) into modular 3D-printed fixtures mounted on a shared $450 \times 450\,\mathrm{mm}$ scene tray. Fixed mechanisms locate onto the tray via pin-and-hole registration, while movable objects use recessed base magnets to hold predefined initial poses during tray transport without impeding manipulation.

\begin{figure}[tbp]
\centering
\includegraphics[width=0.92\linewidth]{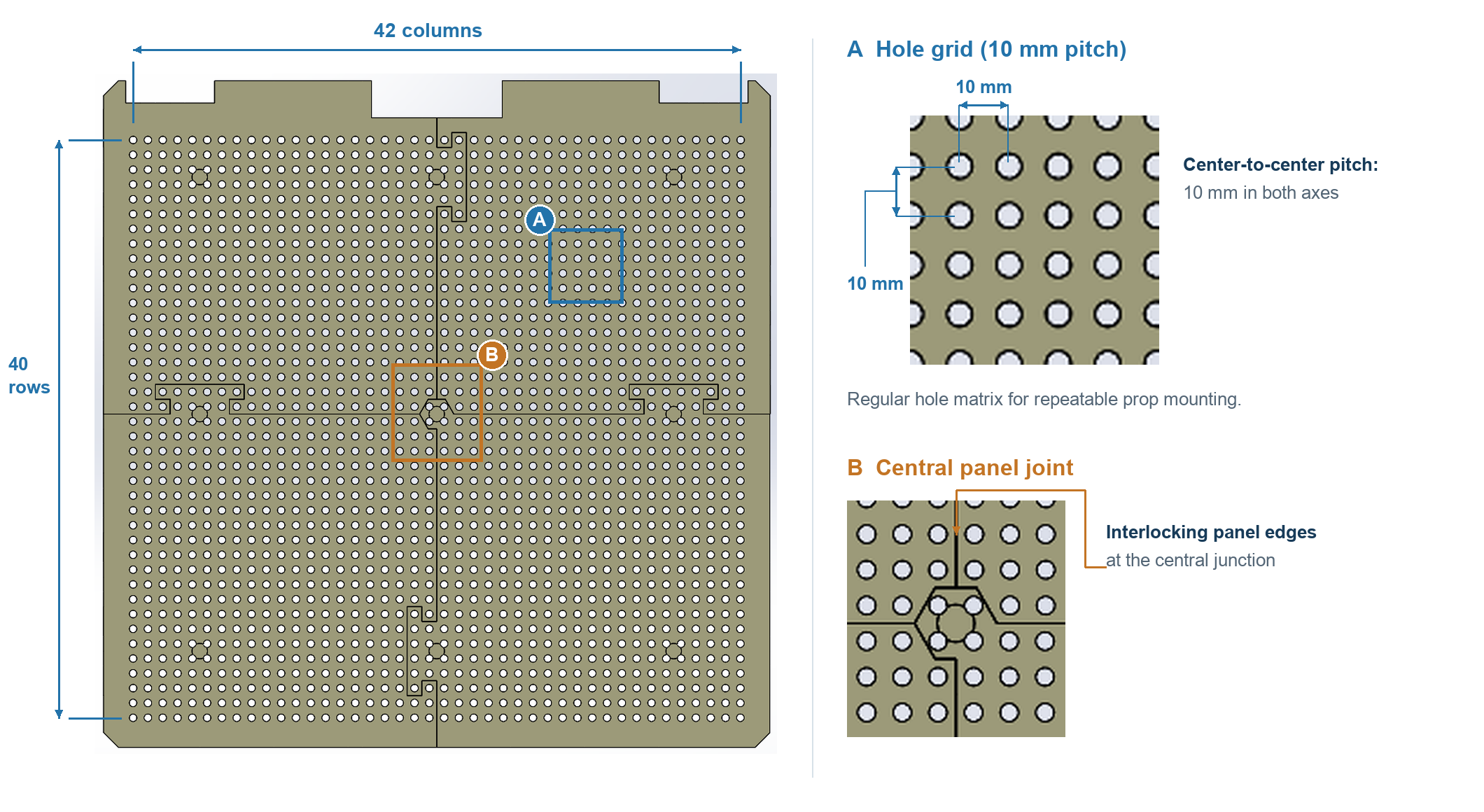}
\caption{Modular $450 \times 450\,\mathrm{mm}$ scene tray showing the $42 \times 40$ locating-hole array ($10\,\mathrm{mm}$ pitch) and a zoomed view of the central seam boundary.}
\label{fig:app-tray}
\end{figure}

As shown in Fig.~\ref{fig:app-tray}, the tray surface carries a regular $42 \times 40$ grid of locating holes ($42$ columns along $+X$, $40$ rows along $-Y$) at a uniform $10\,\mathrm{mm}$ pitch in both directions. Matching fixture bases directly to grid coordinates minimizes setup drift across repeated trials and cross-laboratory replications.

\subsection{Automated Scene-Switching Mechanism}
As detailed in Section~\ref{sec:platform} and Fig.~\ref{fig:scene-switching}, a three-axis stepper-driven ball-screw mechanism transfers scene trays between a $3 \times 3$ storage rack and the shared robot workspace ($1100\,\mathrm{mm}$ vertical and $1300\,\mathrm{mm}$ horizontal screws, $10\,\mathrm{mm/rev}$ lead, $2.78\,\mu\mathrm{m}$ theoretical X/Y resolution at $0.1^\circ$ step, $6.25\,\mu\mathrm{m}$ theoretical Z resolution at $1600\,\mathrm{steps/rev}$, $0.05\,\mathrm{mm}$ software arrival threshold). One complete exchange cycle takes approximately $130\,\mathrm{s}$ and achieved $180/180$ uninterrupted transfers across 20 full evaluation rounds.

During policy rollouts, the active tray remains locked in the workspace. Prior to every tray exchange, policy control is halted and the arm is returned to its safe recovery pose; motion anomalies pause execution for operator confirmation. While tray transport is fully automated, resetting movable objects and restoring switches, doors, drawers, and levers between trials follows the per-trial protocol checklist.

\subsection{Toaster and Microwave Mechanical Assemblies}
\begin{figure}[tbp]
\centering
\includegraphics[width=0.96\linewidth]{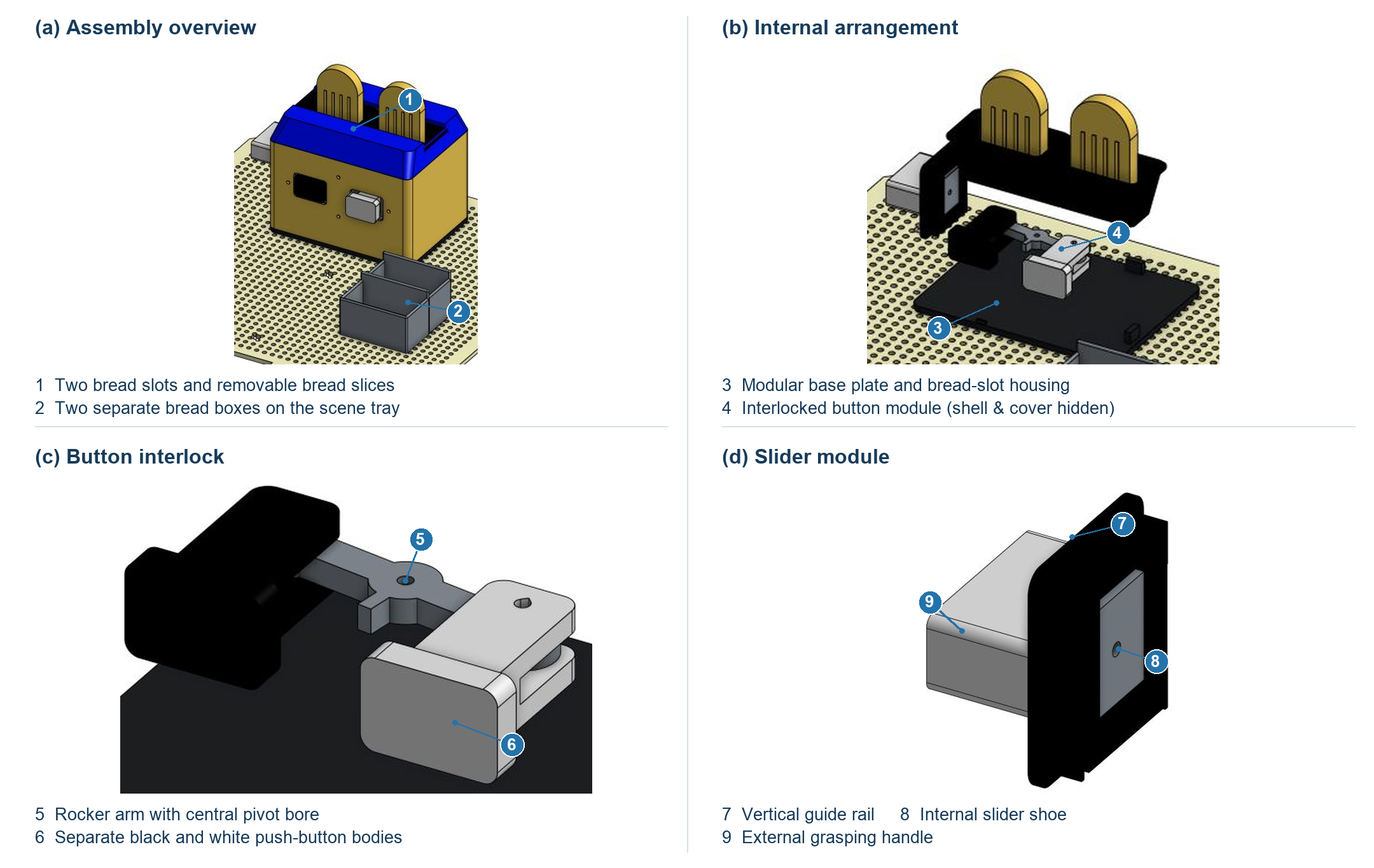}
\caption{Toaster CAD assembly views. (a) Assembled toaster with dual bread boxes; (b) internal layout with housing and top cover hidden; (c) black/white push buttons and central-pivot rocker mechanism; (d) vertical guide rail, slider carriage, and protruding gray lever.}
\label{fig:app-toaster-cad}
\end{figure}

\begin{figure}[tbp]
\centering
\includegraphics[width=0.96\linewidth]{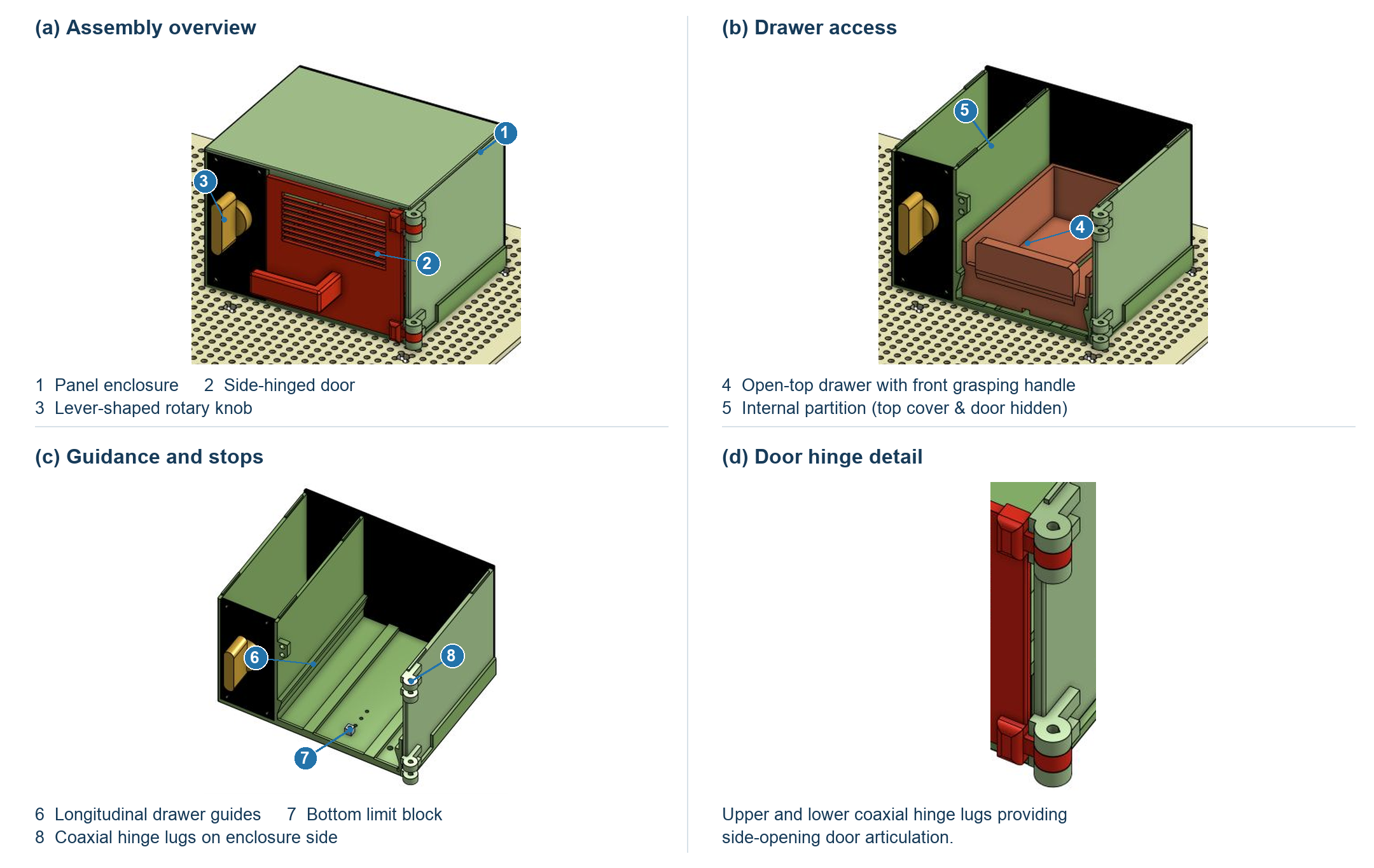}
\caption{Microwave CAD assembly views. (a) Assembled enclosure, side-hinged door, and rotary knob; (b) open drawer and internal partition with top cover and door hidden; (c) bottom drawer guide profile, travel stop, and frame hinge lugs; (d) detail of the coaxial door hinge.}
\label{fig:app-microwave-cad}
\end{figure}

Both appliance fixtures are designed as modular CAD assemblies that decouple internal guides, mechanical stops, and linkages from the external manipulation interfaces:
\begin{itemize}
  \item \textbf{Toaster assembly (Fig.~\ref{fig:app-toaster-cad})}: Comprises a removable outer housing, top cover, base plate, dual bread slots, a linear slide module, and a button module, paired with two bread slices and two independent bread boxes. The slide module uses an internal guide rail, slider carriage, and protruding gray lever for smooth vertical travel. The button module pairs independent black and white keys with a central-pivot rocker arm inside a support frame to enforce mechanical mutual exclusion (pressing one key raises the other).
  \item \textbf{Microwave assembly (Fig.~\ref{fig:app-microwave-cad})}: Comprises a modular enclosure (base, back, side panels, and top cover), an internal partition separating the knob bay from the drawer cavity, a side-hinged door with a front handle, an open-top drawer, and a front-panel rotary knob. Coaxial upper and lower hinge lugs attach the door to the frame; the drawer translates along bottom guide profiles constrained by a travel stop; and the rotary knob features a protruding lever geometry for reliable grasping and clockwise/counterclockwise rotation.
\end{itemize}

\section{Dataset Composition and Splits}
\label{app:data}

\subsection{Policy Training Datasets (PBench-Real and PBench-Sim)}
All five policies are fine-tuned separately on the matched real-world (PBench-Real) and simulated (PBench-Sim) demonstration datasets. Both datasets follow the LeRobot v2.1 format across four scene families---\texttt{desk01}, \texttt{microwave}, \texttt{tic\_tac\_toe}, and \texttt{toaster} (\texttt{toaster\_v2} in simulation)---each containing $1{,}326$ trajectories and $48$ semantic language tasks (Table~\ref{tab:app-dataset}).

\begin{table}[tbp]
\centering
\caption{Composition of the matched PBench-Real and PBench-Sim demonstration datasets (LeRobot v2.1 format).}
\label{tab:app-dataset}
\small
\begin{tabular}{@{}lrrrrr@{}}
\toprule
Scene family & Real episodes & Sim episodes & Real frames & Sim frames & Language tasks \\
\midrule
\texttt{desk01} (block sorting) & 422 & 422 & 298,192 & 295,315 & 9 \\
\texttt{microwave} & 324 & 324 & 163,572 & 164,726 & 11 \\
\texttt{tic\_tac\_toe} (grid placement) & 150 & 150 & 64,076 & 62,369 & 18 \\
\texttt{toaster} / \texttt{toaster\_v2} & 430 & 430 & 177,451 & 183,880 & 10 \\
\midrule
\textbf{Total} & \textbf{1,326} & \textbf{1,326} & \textbf{703,291} & \textbf{706,290} & \textbf{48} \\
\bottomrule
\end{tabular}
\end{table}

Each trajectory records three synchronized RGB streams (wrist, left-rear, and right-rear) at $640 \times 480$ resolution and $30\,\mathrm{FPS}$ (H.264, no audio), totaling $3{,}978$ video files per domain (approximately $6.51\,\mathrm{h}$ single-view duration in PBench-Real and $6.54\,\mathrm{h}$ in PBench-Sim). State and action fields are organized as follows:
\begin{itemize}
  \item \textbf{6-DoF joint space (primary policy interface)}: \texttt{observation.pos\_state} and \texttt{pos\_action} order joints as {\small\texttt{[shoulder\_pan, shoulder\_lift, elbow\_flex, wrist\_flex, wrist\_roll, gripper]}}. Real-world values are normalized to $[-100, 100]$, whereas simulation values are stored in radians.
  \item \textbf{7-DoF end-effector space (auxiliary)}: \texttt{observation.eef\_state} and \texttt{eef\_action} store \texttt{[x, y, z, roll, pitch, yaw, gripper]} relative to the robot base (position in meters; RPY orientation in radians under $R_z(\text{yaw}) R_y(\text{pitch}) R_x(\text{roll})$; real Euler angles wrapped to $[-\pi, \pi]$, simulation angles unwrapped continuously; gripper in $[0, 100]$ for real and radians for simulation).
  \item \textbf{Indexing and task alignment}: Each frame records \texttt{timestamp}, \texttt{frame\_index}, \texttt{episode\_index}, and \texttt{task\_index}. Cross-domain loading aligns tasks via semantic instruction strings.
\end{itemize}

\subsection{Process Annotation Pool and Fixed-Evidence Test Split}
The PBench-VLM process-annotation corpus is drawn from real-world policy rollout videos, totaling $217$ execution episodes ($\approx 3.66\,\mathrm{h}$ single-view duration) and $749$ verified annotated segments ($689$ score-relevant actions, $22$ dangerous events, and $38$ stagnation events), together with synchronized three-view raw videos, clipped segments, and endpoint keyframe images.

For benchmark construction, $2$ episodes with incomplete instruction metadata are removed, leaving $215$ valid source episodes for the full-video diagnostic and the fixed-evidence parent pool. Eighteen continuous-constraint annotations (leaving the blue cube untouched in Task~1-3) are excluded from instantaneous action clips, and $34$ history-dependent prerequisites are excluded from single-frame endpoint questions, producing $969$ fixed-evidence candidate questions ($663$ action, $246$ prerequisite, and $60$ event questions).

To prevent example leakage, test isolation is enforced strictly at the source-episode and linked execution-chain level: $75$ linked source episodes ($361$ questions) associated with review or one-shot exemplars and $3$ development-split episodes ($13$ questions) are excluded, yielding the formal common test set of \textbf{$137$ source episodes and $595$ questions} (Table~\ref{tab:app-splits}).

\begin{table}[tbp]
\centering
\caption{Derivation of the formal fixed-evidence test split from the annotated episode pool.}
\label{tab:app-splits}
\small
\begin{tabular}{@{}lrrrrr@{}}
\toprule
Data tier & Source episodes & Action & Prerequisite & Event & Total \\
\midrule
Fixed-evidence parent pool & 215 & 663 & 246 & 60 & 969 \\
Excluded exemplar / review chains & 75 & 227 & 114 & 20 & 361 \\
Excluded development split & 3 & 8 & 4 & 1 & 13 \\
\midrule
\textbf{Formal common test set} & \textbf{137} & \textbf{428} & \textbf{128} & \textbf{39} & \textbf{595} \\
\bottomrule
\end{tabular}
\end{table}

Among the $428$ formal action questions, $21$ have reference action IDs outside the allowed task vocabulary and $8$ lack outcome or evidence-role references (disjoint sets). Consequently, the valid-reference denominator for joint action accuracy is $399$, while individual fields are evaluated on their respective valid-reference subsets (Table~\ref{tab:app-denominators}). All fixed-evidence metrics are computed under a unified normalized parser.

\begin{table}[tbp]
\centering
\caption{Valid-reference denominators for the formal fixed-evidence test set.}
\label{tab:app-denominators}
\small
\begin{tabularx}{\linewidth}{@{}>{\raggedright\arraybackslash}p{4.0cm}rY@{}}
\toprule
Field or task & Valid references & Denominator definition \\
\midrule
Action identity & 407 & Excludes 21 vocabulary-mismatch questions \\
Action outcome & 420 & Excludes 8 questions missing outcome reference \\
Evidence role & 420 & Excludes 8 questions missing role reference \\
Action joint & 399 & Valid reference for identity, outcome, and role simultaneously \\
Annotated violation reasons & 37 & Action questions with annotated compliance issues \\
Prerequisite & 128 & 90 satisfied, 38 unsatisfied \\
Dangerous events & 13 & Annotated dangerous-event positives \\
Stagnation events & 26 & Annotated stagnation-event positives \\
\bottomrule
\end{tabularx}
\end{table}

\section{Simulation Setup, VLA Configuration, and Detailed Results}
\label{app:sim-vla}

\subsection{Simulation Environment and Demonstration Generation}
The simulation suite (\texttt{PBench-VLA-Sim} v0.5.0) is built on MuJoCo 3.5.0 and aligns with the physical benchmark in language instructions, stage ordering, scoring logic, and \textbf{$30\,\mathrm{Hz}$} control frequency (see Fig.~\ref{fig:views} for a real--simulation view correspondence). The physics timestep is $1\,\mathrm{ms}$, stepping $33/34/33$ physics substeps per $30\,\mathrm{Hz}$ control cycle, preceded by $250$ settling steps at trial initialization.

Simulated policies are fine-tuned exclusively on PBench-Sim (global batch size $32$ on four A100 $40\,\mathrm{GB}$ GPUs for $50{,}000$ steps) and evaluated across five inference seeds ($42\text{--}46$) over all $9 \times 3$ task--round pairs ($135$ simulated trials per policy; $675$ trials across five policies). For simulation demonstration generation, \texttt{desk01} and \texttt{tic\_tac\_toe} are collected by executing scripted simulation experts and filtering for successful rollouts (e.g., $422$ successful episodes retained out of $460$ rollouts for \texttt{desk01}), whereas \texttt{microwave} and \texttt{toaster\_v2} are generated by replaying real-world teleoperated trajectories in simulation with offline multi-view rendering.

\subsection{Simulation Physics, Camera, and Automated Scoring Parameters}
Tables~\ref{tab:app-sim-params} and \ref{tab:app-sim-scorer} specify the simulation physics, coordinate frames, camera geometry, and automated scorer thresholds. The scorer observes only the natural trajectory produced by policy control without advancing additional physics steps; every placement item requires prior valid grasping of the same object (pushing an object into a container without lifting does not earn placement credit). Automatic post-timeout or inter-stage recovery motions earn no policy credit, though any disturbance to an achieved terminal state is reflected in the final-state check.

\begin{table}[hbtp]
\centering
\caption{Simulation physics, coordinate frame, camera, and timeout parameters.}
\label{tab:app-sim-params}
\small
\begin{tabularx}{\linewidth}{@{}>{\raggedright\arraybackslash}p{3.4cm}Y@{}}
\toprule
Parameter group & Configuration \\
\midrule
Engine \& physics & MuJoCo 3.5.0; $1\,\mathrm{ms}$ physics step; $30\,\mathrm{Hz}$ control ($33/34/33$ substep cycle); $250$-step initial settling; global sliding friction $0.6$; \texttt{noslip\_iterations = 5}; $4\times$ MSAA rendering \\
Coordinate frame \& layout & Table $0.450 \times 0.450 \times 0.015\,\mathrm{m}$, top surface $z = 0$, center $(0, 0.225, 0)\,\mathrm{m}$, $+y$ away from robot; base center $(0, -0.04346, 0)\,\mathrm{m}$ rotated $90^\circ$ about $z$; layout files record explicit $9 \times 3$ object poses (\texttt{position\_m}, \texttt{quaternion\_wxyz}) \\
Wrist camera & $640 \times 480$ RGB; vertical FOV $90^\circ$; local mount $(0, 0.060, -0.025)\,\mathrm{m}$; pitch $-20^\circ$; near clip $0.022\,\mathrm{m}$ \\
Left / right rear cameras & $640 \times 480$ RGB; vertical FOV $52.5^\circ$; depression $43.5^\circ$; $26^\circ$ yaw toward midline; $0.650\,\mathrm{m}$ from look-at points $(-0.035, 0.200, 0)$ and $(0.035, 0.200, 0)\,\mathrm{m}$ \\
Timeout \& recovery & Uniform $240\,\mathrm{s}$ per subtask; upon timeout, scoring and penalty logging stop, followed by gripper open, retract, home return, and $1\,\mathrm{s}$ settling \\
\bottomrule
\end{tabularx}
\end{table}

\begin{table}[tbp]
\centering
\caption{Automated simulation scoring thresholds.}
\label{tab:app-sim-scorer}
\small
\begin{tabularx}{\linewidth}{@{}>{\raggedright\arraybackslash}p{3.2cm}Y@{}}
\toprule
Scored event & Automated criterion and threshold \\
\midrule
Valid grasp & Simultaneous contact with fixed and moving gripper jaws, vertical lift $\ge 5\,\mathrm{mm}$ above baseline for $\ge 120\,\mathrm{ms}$ ($4$ frames at $30\,\mathrm{Hz}$); latched once satisfied \\
Grid placement & Cube footprint fully inside target cell with $\ge 0.5\,\mathrm{mm}$ margin, in contact with board, released by arm \\
Block placement & Projected inside target box opening with $\ge 0.50$ solid volume inside, supported by box, off table and released \\
Bread placement & Slot or box bottom provides $\ge 20\%$ self-weight upward support, contact $\le 10\,\mathrm{mm}$ from bottom, released by arm \\
Tiramisu placement & $\ge 0.90$ solid volume inside drawer, supported and released \\
Microwave mechanisms & Door open $\ge 70^\circ$ / closed $\le 5^\circ$; drawer pulled $\ge 70\,\mathrm{mm}$ / pushed $\le 10\,\mathrm{mm}$; knob left $\le -80^\circ$ / right $\ge -10^\circ$ \\
Toaster mechanisms & Lever within $\le 1\,\mathrm{mm}$ of target end-stop; rocker black-button end $\le 0.01\,\mathrm{rad}$, white-button end $\ge 0.15\,\mathrm{rad}$ \\
Arm homing & Exit home tolerance zone, then hold all 6 joints within $\pm 0.04\,\mathrm{rad}$ of $[3.4^\circ, -105.2^\circ, 90.25^\circ, 70^\circ, 0^\circ, -6.7^\circ]$ for $1\,\mathrm{s}$ (policy-executed in Task~1-3) \\
\bottomrule
\end{tabularx}
\end{table}

\subsection{VLA Fine-Tuning and Deployment Setup}
All five policies are fine-tuned from their released pretrained checkpoints for $50{,}000$ steps with a learning rate of $1 \times 10^{-5}$ on the identical demonstration dataset within each domain: real-world policies use a global batch size of $128$ ($16 \times 8$), whereas simulation policies use a global batch size of $32$ on four A100 $40\,\mathrm{GB}$ GPUs. All policies share a unified 6-DoF absolute joint-position action space and a $30\,\mathrm{Hz}$ \texttt{chunked\_sync} control interface, using an action chunk length of $50$ for $\pi_0$, $\pi_{0.5}$, LingBot-VLA, and LingBot-VLA-v2, and $30$ for Xiaomi-Robotics-0, while preserving each model's native image preprocessing (Table~\ref{tab:app-vla-config}). Every command passes finite-value and motion-safety checks prior to execution.

\begin{table}[tbp]
\centering
\caption{Fine-tuning and deployment configurations for the five evaluated VLA policies. All models are trained for $50{,}000$ steps with learning rate $1 \times 10^{-5}$; global batch size is $128$ ($16 \times 8$) for real-world training and $32$ (four A100 $40\,\mathrm{GB}$ GPUs) for simulation training.}
\label{tab:app-vla-config}
\small
\begin{tabularx}{\linewidth}{@{}>{\raggedright\arraybackslash}p{2.9cm}cccclY@{}}
\toprule
Policy & Steps & Batch (R/S) & LR & Chunk & Per-view preprocessing & Control interface \\
\midrule
$\pi_0$ & 50,000 & 128 / 32 & $10^{-5}$ & 50 & $224 \times 224$, letterbox & $30\,\mathrm{Hz}$, 6-DoF joint pos. \\
$\pi_{0.5}$ & 50,000 & 128 / 32 & $10^{-5}$ & 50 & $224 \times 224$, letterbox & $30\,\mathrm{Hz}$, 6-DoF joint pos. \\
LingBot-VLA & 50,000 & 128 / 32 & $10^{-5}$ & 50 & $224 \times 224$, resize & $30\,\mathrm{Hz}$, 6-DoF joint pos. \\
LingBot-VLA-v2 & 50,000 & 128 / 32 & $10^{-5}$ & 50 & $256 \times 256$, resize & $30\,\mathrm{Hz}$, 6-DoF joint pos. \\
Xiaomi-Robotics-0 & 50,000 & 128 / 32 & $10^{-5}$ & 30 & $[256, 320]$, resize & $30\,\mathrm{Hz}$, 6-DoF joint pos. \\
\bottomrule
\end{tabularx}
\end{table}

\subsection{Task-Level Simulation Evaluation Breakdown}
Table~\ref{tab:app-sim-breakdown} reports the per-task simulation scores summed across the three rounds (each round averaged over five inference seeds $42\text{--}46$, maximum $3.000$ per task and $27.000$ overall) together with the difference relative to the real-world totals in Table~\ref{tab:vla}.

\begin{table}[tbp]
\centering
\caption{Task-level simulation results and differences relative to real-world execution (Table~\ref{tab:vla}). Each entry reports the five-seed mean summed over three rounds (maximum $3.000$ per task), followed in parentheses by $\Delta = \text{Sim} - \text{Real}$ (in points for tasks and totals; in percentage points for normalized credit). Methods follow descending simulation score; bold marks row maxima.}
\label{tab:app-sim-breakdown}
\footnotesize
\setlength{\tabcolsep}{3.5pt}
\begin{tabularx}{\linewidth}{@{}ll*{5}{C}@{}}
\toprule
Task & Scene & $\pi_{0.5}$ & \shortstack{Xiaomi-\\Robotics-0} & \shortstack{LingBot-\\VLA-v2} & $\pi_0$ & \shortstack{LingBot-\\VLA} \\
\midrule
1-1 & Grid & 1.200 ($-0.800$) & 1.400 ($-1.100$) & 1.200 ($-0.300$) & \textbf{1.800} ($+0.300$) & 1.100 ($-0.400$) \\
1-2 & Sorting & \textbf{2.525} ($-0.475$) & 0.800 ($-1.450$) & 2.375 ($-0.375$) & 0.775 ($-1.975$) & 1.475 ($+0.475$) \\
1-3 & Sorting & \textbf{0.900} ($-0.750$) & 0.330 ($-1.470$) & 0.390 ($-1.510$) & 0.390 ($-0.960$) & 0.180 ($-0.570$) \\
\midrule
2-1 & Toaster & 1.950 ($-0.425$) & \textbf{2.650} ($+0.025$) & 2.063 ($+1.188$) & 0.788 ($-0.963$) & 1.363 ($+0.488$) \\
2-2 & Toaster & 1.200 ($+0.325$) & \textbf{1.313} ($+0.313$) & 1.113 ($+0.738$) & 1.113 ($+0.363$) & 0.913 ($+0.663$) \\
2-3 & Toaster & 0.300 ($+0.050$) & \textbf{1.088} ($-0.038$) & 0.638 ($+0.138$) & 0.500 ($0.000$) & 0.350 ($+0.350$) \\
\midrule
3-1 & Microwave & 2.640 ($+0.240$) & \textbf{2.980} ($-0.020$) & 2.840 ($+1.240$) & 1.680 ($-0.220$) & 0.950 ($-0.050$) \\
3-2 & Microwave & 1.580 ($+0.580$) & \textbf{1.880} ($+0.180$) & 0.360 ($+0.360$) & 1.120 ($+0.020$) & 0.380 ($+0.380$) \\
3-3 & Microwave & \textbf{1.240} ($+0.140$) & 0.320 ($-1.080$) & 0.300 ($+0.300$) & 0.080 ($+0.080$) & 0.190 ($+0.190$) \\
\midrule
\multicolumn{2}{@{}l}{Total / 27} & \textbf{13.535} ($-1.115$) & 12.760 ($-4.640$) & 11.278 ($+1.778$) & 8.245 ($-3.355$) & 6.900 ($+1.525$) \\
\multicolumn{2}{@{}l}{Norm.\ (\%)} & \textbf{50.13} ($-4.13$) & 47.26 ($-17.19$) & 41.77 ($+6.58$) & 30.54 ($-12.43$) & 25.56 ($+5.65$) \\
\bottomrule
\end{tabularx}
\end{table}

\section{Process Annotation and Fixed-Evidence VLM Evaluation}
\label{app:vlm}

\subsection{Annotation Objects and Output Schema}
PBench-VLM decouples physical action completion, procedural compliance, and stage-advancement prerequisites:
\begin{itemize}
  \item \textbf{Action clips}: Intervals span from the onset of target interaction to the end of the action or clear attempt. Failed attempts must exhibit clear interaction intent; merely approaching an object or closing the gripper in free space does not constitute a valid grasp.
  \item \textbf{Anomaly events}: Dangerous events cover forceful unintended contact or mechanical jamming, spanning from the first anomaly until human recovery begins. Stagnation events capture persistent lack of progress on an unfinished required operation (e.g., repeated failed attempts), distinguished from slow steady progress.
  \item \textbf{Prerequisites}: Cover $10$ mechanism and object states directly verifiable from an endpoint multi-view image (e.g., microwave door/drawer state, bread presence in a box).
\end{itemize}
Table~\ref{tab:app-vlm-schema} defines the structured JSON output fields required in fixed-evidence evaluation.

\begin{table}[tbp]
\centering
\caption{Structured output schema for fixed-evidence PBench-VLM evaluation.}
\label{tab:app-vlm-schema}
\small
\begin{tabularx}{\linewidth}{@{}>{\raggedright\arraybackslash}p{3.6cm}Y@{}}
\toprule
Output field & Semantic definition and scoring criterion \\
\midrule
\texttt{rubric\_id} & Action identifier within the task's allowed vocabulary (grasp vs.\ place and door vs.\ drawer are encoded separately) \\
\texttt{action\_result} & Physical outcome: \texttt{completed}, \texttt{attempted\_not\_completed}, or \texttt{unobservable} \\
\texttt{evidence\_role} & Procedural role: \texttt{positive} (compliant credit), \texttt{negative} (failed attempt), or \texttt{penalty} (rule violation) \\
\texttt{compliance\_issues} & List of violation reasons (e.g., premature execution, wrong source, wrong target, wrong order, forbidden action) \\
\texttt{prerequisite\_id / status} & Target prerequisite identifier and satisfaction status (ID must match the queried condition) \\
\texttt{danger / stagnation} & Presence judgment for dangerous and stagnation events (evaluated by positive-event recall) \\
\bottomrule
\end{tabularx}
\end{table}

\subsection{Input Formatting, Inference Setup, and Metrics}
Fixed-evidence evaluation covers \qwenA, \qwenB, and \proc\ under \emph{zero-shot} (task definition and JSON schema only) and \emph{one-shot} (adding one fixed visual exemplar per judgment type) prompting. Three-view observations are horizontally concatenated in wrist, left-rear, right-rear order into $1920 \times 480$ frames ($1280 \times 480$ without padding for two-view ablations). Video clips are capped at $32$ sampled frames with secondary processor subsampling disabled. All models share unified inference settings: $65{,}536$-token context limit, $4{,}096$ max output tokens, $\text{temperature} = 0$, thinking mode disabled, single-request concurrency, and single-pass inference without automatic retries.

Metrics are computed as follows:
\begin{itemize}
  \item \textbf{Action metrics}: Identity ($407$), outcome ($420$), and role ($420$) accuracies are computed on their respective valid-reference sets; joint accuracy ($399$) requires all three fields to be legal and simultaneously correct.
  \item \textbf{Violation reasons}: Evaluated on the $37$ action questions with annotated compliance issues via full-set coverage ($G \subseteq P$ for a legal predicted set $P$); duplicate or illegal labels invalidate the output.
  \item \textbf{Prerequisites and events}: Prerequisites ($128$) require both the condition ID and status to be correct; dangerous ($13$) and stagnation ($26$) events report positive-event recall.
  \item \textbf{Invalid outputs}: Missing responses, schema violations, or failed requests on valid-reference questions are counted as errors without shrinking denominators.
\end{itemize}

\section{Full-Video Retrieval and Temporal Matching}
\label{app:worldmm}

\subsection{Agent Framework and Budget Configuration}
Full-video evaluation uses the WorldMM video-agent framework~\cite{worldmm} across all $215$ valid execution episodes as a full-pool diagnostic. The retrieval tools, prompt templates, and video input format are held fixed while swapping only the underlying VLM. No human event boundaries are supplied; the agent must autonomously discover events, localize their intervals, and classify their attributes.

All runs use a zero-shot tool configuration with WorldMM's episodic, semantic, and visual memory modules enabled, taking lossless $1920 \times 480$, $30\,\mathrm{FPS}$ horizontally concatenated three-view videos. Models are deployed on a single GPU in BF16 precision with a $65{,}536$-token context window and single-request concurrency. Per-question retrieval budgets are capped at $512$ model calls, $262{,}144$ cumulative output tokens, $8{,}192$ cumulative images ($\le 64$ per call), $5$ retrieval rounds, and a $5{,}400\,\mathrm{s}$ wall-clock timeout.

\subsection{Temporal Matching Rules and Metric Definitions}
Predicted intervals $P$ and reference intervals $G$ are represented as half-open intervals with temporal intersection over union $\operatorname{tIoU}(P, G) = |P \cap G| / |P \cup G|$. One-to-one optimal matching is solved at thresholds $\theta \in \{0.3, 0.5, 0.7\}$ strictly within the same episode, view configuration, and event type (plus identical \texttt{rubric\_id} for actions). The assignment maximizes match count first and total tIoU second, preventing a single spanning prediction from matching multiple reference events.

Action outcome, evidence role, and compliance reasons are checked only after temporal assignment. Action joint recall counts matched actions whose outcome and role are both correct, keeping all eligible reference actions in the denominator. Table~\ref{tab:app-worldmm-metrics} summarizes the metric denominators used in Table~\ref{tab:worldmm} and Fig.~\ref{fig:temporal}.

\begin{table}[tbp]
\centering
\caption{Full-video diagnostic metric definitions and denominators across the 215 evaluation episodes.}
\label{tab:app-worldmm-metrics}
\small
\begin{tabularx}{\linewidth}{@{}>{\raggedright\arraybackslash}p{4.2cm}rY@{}}
\toprule
Metric & Denominator & Definition \\
\midrule
Action localization recall & 283 & Fraction of eligible reference actions matched above $\theta$ with correct \texttt{rubric\_id} \\
Action joint recall & 283 & Fraction of eligible reference actions matched with correct outcome and evidence role \\
Dangerous-event recall & 22 & Fraction of annotated dangerous events matched above $\theta$ \\
Stagnation-event recall & 38 & Fraction of annotated stagnation events matched above $\theta$ \\
Individual violation-reason recall & 16 & Fraction of annotated compliance reasons recovered on matched actions \\
\bottomrule
\end{tabularx}
\end{table}

\section{Repeatability Verification and Qualitative Cases}
\label{app:cases}

\subsection{Additional Repeated Trials}
Beyond the primary three-round evaluation (Table~\ref{tab:vla}), we executed five additional repetitions per task for $\pi_{0.5}$ and Xiaomi-Robotics-0 on five representative tasks ($50$ trials total) to quantify run-to-run variance. As reported in Table~\ref{tab:repeatability}, single-stage spatial selection (Task~1-1) is completely deterministic for both policies ($1.0000 \pm 0.0000$), whereas multi-stage toaster manipulation (Task~2-1) exhibits substantial variance ($0.9375 \pm 0.1398$ for $\pi_{0.5}$ and $0.7500 \pm 0.3423$ for Xiaomi-Robotics-0), confirming that multi-trial evaluation is essential for reliable policy comparison on long-horizon tasks.

\subsection{Representative Instruction-Following and Subtask-Boundary Violations}
\begin{figure}[p]
\centering
\begin{subfigure}{\linewidth}
  \centering
  \includegraphics[width=\linewidth]{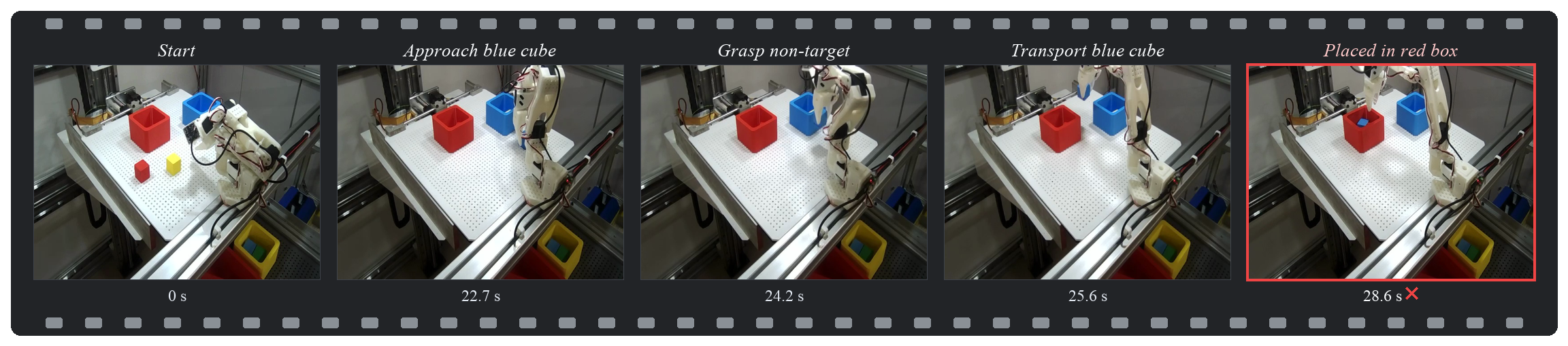}
  \caption{Task~1-3 non-target blue-cube violation ($t = 22.7\text{--}28.6\,\mathrm{s}$, left-rear view): the policy grasps and moves the blue cube that must remain untouched on the table.}
  \label{fig:app-case-blue}
\end{subfigure}
\vspace{6pt}
\begin{subfigure}{\linewidth}
  \centering
  \includegraphics[width=\linewidth]{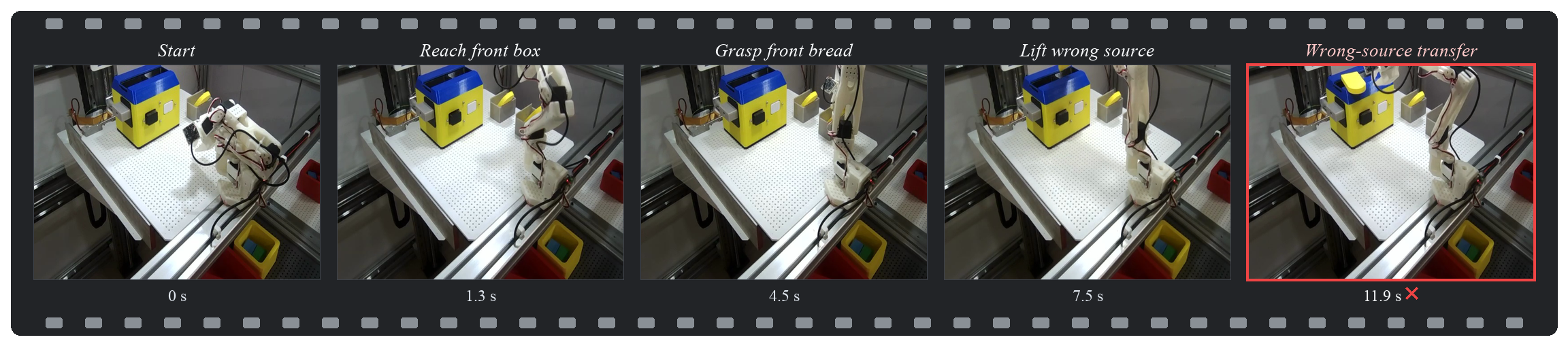}
  \caption{Task~2-3 wrong bread-source violation ($t = 1.3\text{--}11.9\,\mathrm{s}$, left-rear view): instead of using only the rear-box slice, the policy manipulates the forbidden front-box bread.}
  \label{fig:app-case-bread}
\end{subfigure}
\vspace{6pt}
\begin{subfigure}{\linewidth}
  \centering
  \includegraphics[width=\linewidth]{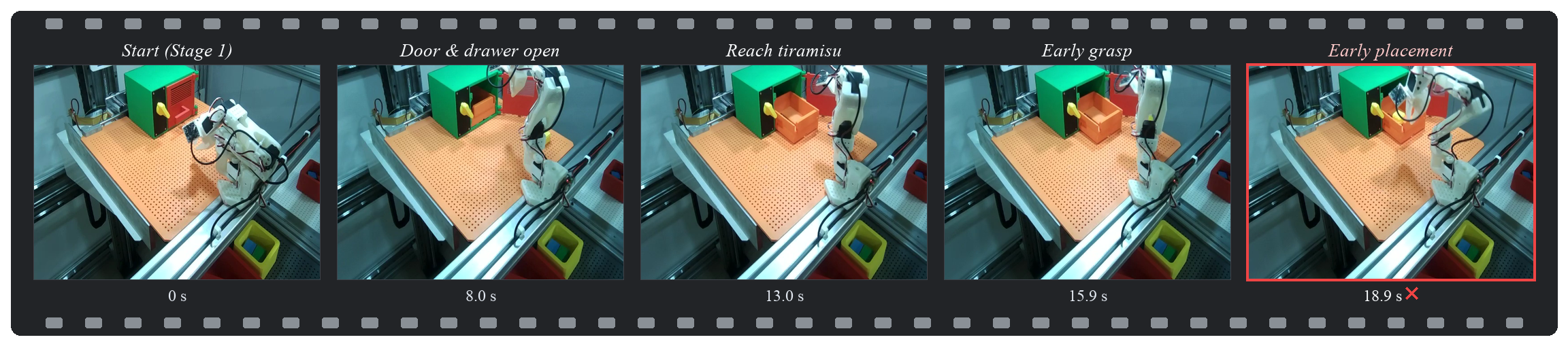}
  \caption{Task~3-1 Stage~1 premature tiramisu execution (grasp $t = 13.0\text{--}15.9\,\mathrm{s}$, place $t = 16.4\text{--}18.9\,\mathrm{s}$, left-rear view): the policy prematurely grasps and places the tiramisu during the door-and-drawer stage.}
  \label{fig:app-case-early}
\end{subfigure}
\caption{Qualitative rollout filmstrips illustrating three representative procedural violations in real-world VLA evaluation. Each strip shows five chronologically ordered keyframes from the left-rear camera; the red-bordered frame ($\times$) highlights the rule-violating action.}
\label{fig:app-qualitative}
\end{figure}

Real-world rollouts highlight three recurring procedural failure modes that motivate separating physical action completion from task-rule compliance (Fig.~\ref{fig:app-qualitative}):
\begin{enumerate}[itemsep=2pt,topsep=3pt]
  \item \textbf{Non-target object constraint violation (Task~1-3, Fig.~\ref{fig:app-qualitative}a)}: Every policy except LingBot-VLA-v2 grasped or displaced the forbidden blue cube. Although physically complete, this violates the continuous constraint to leave the blue cube untouched.
  \item \textbf{Source and quantity constraint violation (Task~2-3, Fig.~\ref{fig:app-qualitative}b)}: When instructed to process only the rear-box bread slice, all policies reverted to training habits by manipulating the front-box slice or attempting a two-slice sequence, triggering source-error penalties.
  \item \textbf{Subtask-boundary overshoot (Tasks~3-1 and 3-2, Fig.~\ref{fig:app-qualitative}c)}: During Stage~1 (door opening and drawer pulling only), every policy except Xiaomi-Robotics-0 prematurely grasped and inserted the tiramisu, violating multi-stage instruction boundaries despite reaching a plausible final state.
\end{enumerate}

